\documentclass[letterpaper]{article} 
\usepackage{aaai2027}  
\usepackage[hyphens]{url}  
\usepackage{graphicx} 
\usepackage{natbib}  
\usepackage{caption} 
\usepackage{algorithm}
\usepackage{algorithmic}

\usepackage{newfloat}
\usepackage{listings}

\usepackage{pdfpages}

\usepackage{multirow}
\DeclareCaptionStyle{ruled}{labelfont=normalfont,labelsep=colon,strut=off} 
\floatstyle{ruled}
\newfloat{listing}{tb}{lst}{}
\floatname{listing}{Listing}

\usepackage{booktabs}

\title{MODO: Moment-Optimized Distribution Learning for Pre-Trained Model-Based Class-Incremental Learning}
\author {
    Qianding Huang\textsuperscript{\rm 1},
    Yang Liu\textsuperscript{\rm 1},
    Shuaibo Feng\textsuperscript{\rm 1},
    Yu Peijia\textsuperscript{\rm 1},
    Zuoqi Tang\textsuperscript{\rm 1}\corresponding,
    Guangqian Kong\textsuperscript{\rm 1},
    Qi Wang\textsuperscript{\rm 1}
}
\affiliations {
    \textsuperscript{\rm 1}Guizhou Provincial Laboratory of Big Data, College of Computer Science and Technology, Guizhou University, Guiyang, Guizhou 550025, China\\
    \{gs.qdhuang25, zqtang\}@gzu.edu.cn
}

\newcommand{\best}[1]{\textbf{#1}}
\newcommand{\second}[1]{\underline{#1}}
\newcommand{\third}[1]{\textit{#1}}
\newcommand{\cmark}{\ensuremath{\surd}}
\newcommand{\xmark}{\ensuremath{\times}}

\begin{document}

\maketitle

\begin{abstract}
Exemplar-free pre-trained model-based class-incremental learning (PTM-CIL) requires learning classes that arrive sequentially without retaining previous samples. 
Existing methods typically freeze the pre-trained visual encoder and preserve historical knowledge through compact class-distribution moments. 
While freezing prevents representation drift, class distributions may still overlap locally in the feature space. 
Classifier adaptation can alter the decision boundaries but does not directly reshape the underlying distribution geometry. 
Moreover, existing methods mainly use retained moments for classifier construction or pseudo-feature generation, leaving old-class distributions fixed after their samples are discarded.
We propose Moment-Optimized Distribution Learning (MODO), which directly reshapes the distributions of all seen classes in moment space. 
MODO learns a shared linear Distribution Optimization Layer whose effects on class means and covariances can be computed exactly, enabling distribution optimization without replaying old samples or sampling pseudo-features. 
We further introduce a hard-pair-aware objective that contrasts inter-class mean displacement with covariance-induced directional dispersion while emphasizing locally confusable pairs. 
The optimized moments are then used to construct a regularized shared-covariance Gaussian discriminant classifier in closed form.
Extensive experiments on standard benchmarks show that MODO achieves competitive or superior accuracy with substantially lower training time than recent PTM-CIL methods.
\end{abstract}

\begin{links}
    \link{Code}{https://github.com/GZU-SAMLab/MODO}
\end{links}

\section{Introduction}

Class-incremental learning (CIL) requires a recognition system to
acquire new categories while preserving performance on previously
learned ones. The problem is particularly challenging in the
exemplar-free setting, where old training images cannot be retained
because of memory, privacy, or deployment constraints
~\cite{delange2021continual,masana2022class,vandeven2022three}.
Conventional approaches mitigate forgetting through replay,
distillation, regularization, or model expansion
~\cite{kirkpatrick2017overcoming,li2017learning,
rebuffi2017icarl,zhou2023model}, but often store historical data or
repeatedly update the representation.

\begin{figure}[t]
\centering
\includegraphics[width=1\columnwidth]{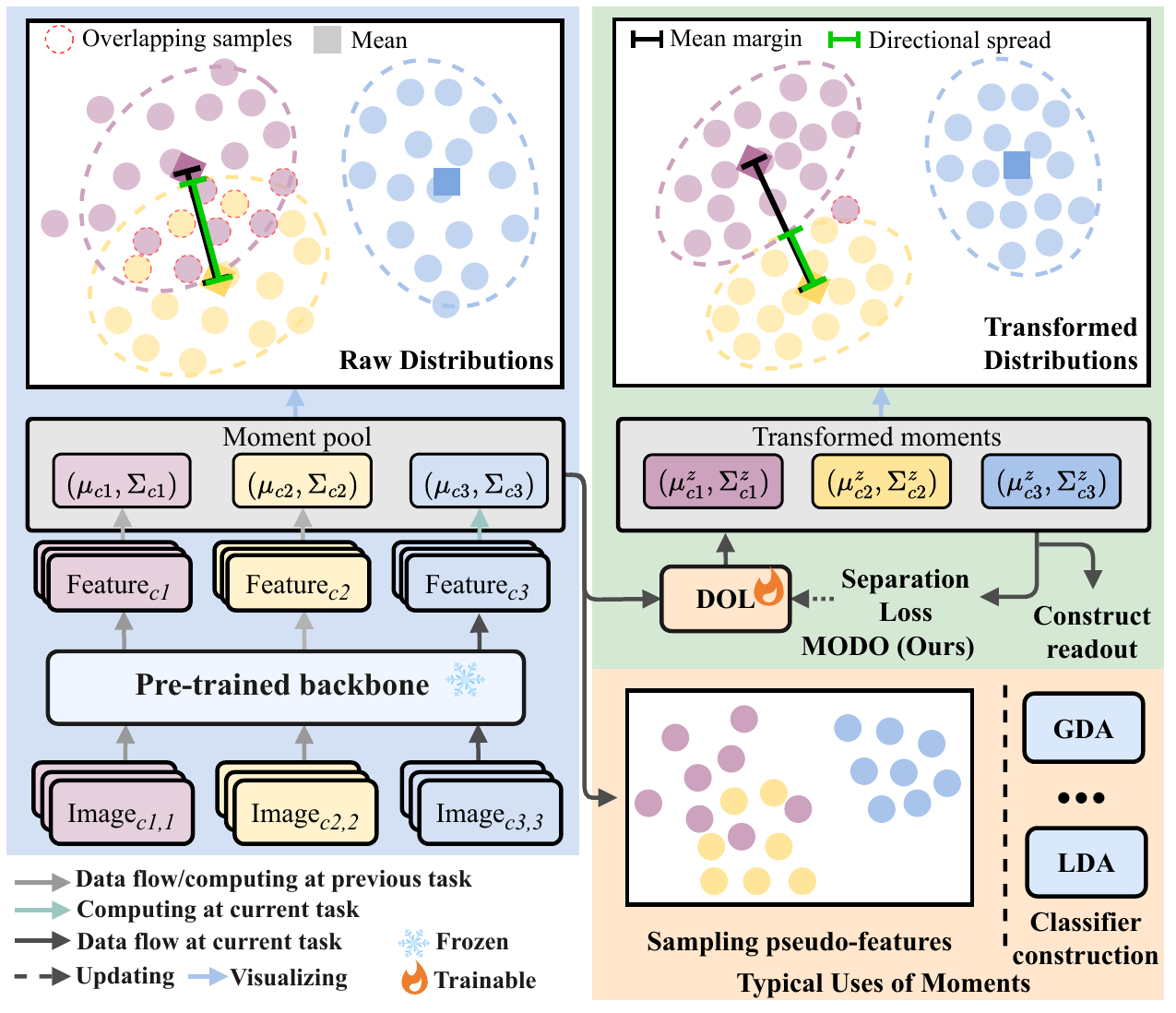}
\caption{A frozen pre-trained representation may still contain locally overlapping class pairs. Rather than using class moments only for pseudo-feature synthesis or classifier construction, MODO learns a shared linear Distribution Optimization Layer to directly reshape the geometry of all seen classes using retained moments, without replay.
In \(\mathrm{Image}_{c,t}\), \(c\) denotes the class and \(t\) the task in which $c$ is introduced.}
\label{fig:motivation}
\end{figure}

Large-scale pre-trained models have shifted CIL toward a different regime. 
PTM-based methods commonly freeze a strong visual encoder and adapt only lightweight downstream components~\cite{zhou2025revisiting,zhou2024ease}. 
Freezing substantially reduces representation drift, but it also fixes the feature geometry induced by the pre-trained model. 
As the label space expands, most classes may remain well separated while a small number of locally entangled pairs become the main source of confusion. 
Thus, preserving a representation does not guarantee that its class distributions are optimally arranged for the evolving label space.

This limitation is especially important in exemplar-free PTM-CIL.
After old images are discarded, previous classes are often represented only by compact statistics such as means and covariances. 
Existing methods use these moments for prototype or discriminant readouts~\cite{zhou2025revisiting,hayes2020lifelong,shah2023xlda,momeni2025klda}, or to generate pseudo-features for representation adjustment~\cite{huang2024rapf}. 
In both cases, the retained moments primarily support recognition or reconstruction; 
they do not directly optimize the geometry of old-class distributions. 
A classifier may change the decision rule, but it leaves the underlying distributions fixed. Figure~\ref{fig:motivation} therefore motivates a different question: 
\emph{can retained moments serve not only as memory for recognition, but also as optimization signals for reshaping all seen-class distributions after old samples are removed?}

To answer this question, we design the optimization around the information naturally preserved by the retained first- and second-order moments. 
Since an old class is represented only by its mean and covariance, the effect of any transformation on that class must be computable from these statistics alone.
Generic nonlinear or sample-dependent mappings generally violate this requirement because their transformed moments depend on unavailable samples or higher-order information. 
Linear mappings, by contrast, preserve the moment representation: both the transformed mean and covariance can be computed exactly. 
Moreover, because most class pairs
may already be well separated, the optimization should concentrate on
the locally difficult pairs. Mean distance alone is insufficient for
this purpose, since classes with distinct centers can still overlap
substantially when their distributions spread along the direction
connecting them.

Motivated by these properties, we introduce \emph{Moment-Optimized Distribution Learning} (MODO), an exemplar-free PTM-CIL framework designed to exploit the closure of first- and second-order moments under linear transformations. 
MODO learns a single shared linear \emph{Distribution Optimization Layer} (DOL) from the moments of all seen classes, allowing old and new distributions to be optimized jointly without replay or pseudo-feature sampling. 
To make use of the retained second-order information, MODO further introduces a hard-pair-aware separability score that contrasts the transformed mean margin with the covariance-induced directional dispersion of each class. 
Its exponential aggregation assigns greater emphasis to poorly separated pairs, while the score itself admits a directional risk interpretation. 
Finally, a regularized shared-covariance GDA classifier is constructed directly from the optimized moments. 
The encoder remains frozen, and MODO retains only one shared DOL rather than accumulating task-specific transformation modules.

Our contributions are threefold:
(1) We formulate exemplar-free PTM-CIL as moment-guided distribution optimization rather than classifier adaptation on fixed moments.
(2) We develop MODO with exact linear moment propagation, hard-pair-aware separation, and a closed-form GDA readout.
(3) Experiments on standard benchmarks show strong performance, improved hard-pair separability, and low training cost.

\section{Related Work}

\paragraph{Pre-trained model-based CIL.}
Pre-trained model-based class-incremental learning (PTM-CIL) exploits the transferability of large-scale visual or vision--language models to reduce the need for continual representation learning. 
Some methods directly construct classifiers over frozen features or maintain expandable feature subspaces~\cite{zhou2025revisiting,zhou2024ease}. 
Prompt-based approaches adapt pre-trained models through task- or class-specific prompts and lightweight modules~\cite{wang2022learning,wang2022dualprompt,smith2023coda,zhou2025learning}. 
Other studies adjust and fuse visual representations~\cite{huang2024rapf}, inject external semantic
knowledge~\cite{zhou2025engine}, compensate for the vision--language modality gap~\cite{huang2025mgclip}, or introduce intermediate bridge-layer adaptation~\cite{li2026bofa}. 
These approaches improve continual recognition through different adaptation mechanisms, while the class geometry induced by the frozen representation is generally treated as fixed once historical samples become unavailable.

\paragraph{Exemplar-free and moment-based continual learning.}
Exemplar-free CIL preserves historical knowledge without retaining old training images. 
Feature-based methods reconstruct or adjust old representations through feature translation, current-data-assisted recovery, or learnable drift compensation~\cite{petit2023fetril,goswami2024resurrecting,
gomezvilla2024ldc}. 
With a frozen pre-trained encoder, compact class statistics provide another form of historical memory. 
Class means support nearest-prototype recognition~\cite{zhou2025revisiting}, while second-order statistics enable covariance-aware classifiers such as streaming or large-scale LDA~\cite{hayes2020lifelong,shah2023xlda}. 
KLDA extends this direction through kernel discriminant analysis over frozen foundation-model features~\cite{momeni2025klda}. 
Gaussian modeling methods such as SLCA~\cite{zhang2023slca}, SSIAT~\cite{tan2024semantically}, and RAPF~\cite{huang2024rapf} estimate class means and covariances, but sample pseudo-features for classifier alignment or representation adjustment.
SLCA and SSIAT also update the encoder across tasks, so old-class statistics become stale and need post-hoc alignment or shift compensation.
Across these methods, retained moments primarily serve as compact memory for recognition, classifier construction, compensation, or feature synthesis, leaving the stored distributions themselves unchanged.

\paragraph{Metric learning and distribution transformations.}
Metric learning improves discriminability by learning a distance metric or feature transformation from labeled observations~\cite{xing2002metric,weinberger2009lmnn,kulis2013metric}.
Classical LDA derives a discriminant subspace using global within-class and between-class scatter~\cite{fisher1936lda}, whereas whitening and decorrelation methods reshape second-order feature statistics~\cite{huang2018decorrelated,siarohin2019whitening}. 
Distribution alignment methods, including optimal-transport-based approaches, further transform empirical source distributions toward target distributions~\cite{courty2017optimal,peyre2019computational}.
However, these methods typically assume access to training samples or empirical distribution supports in a fixed-data setting. 
In exemplar-free CIL, historical classes are available only through retained statistics, requiring transformations whose effects on old distributions can be determined without revisiting their samples.
Direct feature-space optimization under this moment-only information constraint remains comparatively underexplored.

\section{Preliminaries}

\subsection{Problem Setup}

We consider exemplar-free class-incremental learning with a frozen pre-trained visual encoder. At incremental task \(t\), the training set \(\mathcal D_t=\{(I_n,y_n)\}\) contains samples from a set of new classes \(\mathcal C_t^{\mathrm{new}}\). 
The class sets are disjoint across tasks, i.e.,
\[
\mathcal C_t^{\mathrm{new}}
\cap
\mathcal C_{1:t-1}
=
\emptyset,
\]
where
\[
\mathcal C_{1:t}
=
\bigcup_{\tau=1}^{t}
\mathcal C_\tau^{\mathrm{new}}
\]
denotes all classes observed up to task \(t\). 
Samples from previous tasks are unavailable, and the model is evaluated over \(\mathcal C_{1:t}\) without access to the task identity.

A fixed encoder \(f_\theta(\cdot)\) maps an image \(I\) to a
\(d\)-dimensional feature vector:
\begin{equation}
x=f_\theta(I).
\label{eq:feature}
\end{equation}
Since \(f_\theta\) remains frozen throughout the incremental process, features from different tasks share the same representation space.

\subsection{Moment Memory}

For each class \(c\), let
\[
\mathcal X_c=\{x_n:y_n=c\}
\]
denote the set of its \(N_c\) encoded training features for class \(c\).
We retain the empirical class mean
\begin{equation}
\mu_c
=
\frac{1}{N_c}
\sum_{x_n\in\mathcal X_c}x_n
\label{eq:class_mean}
\end{equation}
and covariance
\begin{equation}
\Sigma_c
=
\frac{1}{N_c-1}
\sum_{x_n\in\mathcal X_c}
(x_n-\mu_c)(x_n-\mu_c)^\top.
\label{eq:class_cov}
\end{equation}
After task \(t\), the retained moment pool is
\begin{equation}
\mathcal M_t
=
\{(\mu_c,\Sigma_c):c\in\mathcal C_{1:t}\}.
\label{eq:moment_pool}
\end{equation}

For an old class, \((\mu_c,\Sigma_c)\) constitutes its only retained class-specific information. 
Because the encoder is frozen, these moments remain in the same feature coordinate system as those of new classes.
Consequently, any subsequent operation on an old-class distribution must be computable solely from its retained moments.
The theoretical analysis is stated in terms of population moments, while the empirical moments in
Equations~(\ref{eq:class_mean})--(\ref{eq:class_cov}) are used as plug-in estimates in practice.

\section{Method}

\paragraph{Overview.}
At task \(t\), the moments of the new classes are appended to \(\mathcal M_{t-1}\) to form \(\mathcal M_t\), and the DOL is initialized as the identity matrix. 
The DOL maps all class moments into a shared transformed space and is optimized using a pairwise separation loss that emphasizes class pairs with low directional separability. 
The objective improves their geometry by enlarging the inter-class mean margin and/or reducing within-class dispersion along the pairwise discrimination direction. 
A regularized shared-covariance GDA classifier is then constructed from the optimized moments. 
The moment pool is maintained in the original frozen feature space; transformed moments are used only for DOL optimization and classifier construction.
Algorithm~\ref{alg:modo}  summarizes the procedure.

\begin{algorithm}[t]
\caption{MODO Training at Incremental Task \(t\)}
\label{alg:modo}
\begin{algorithmic}[1]
\REQUIRE Frozen encoder \(f_\theta\); task data \(\mathcal D_t\);
moment pool \(\mathcal M_{t-1}\); seen classes
\(\mathcal C_{1:t}\); optimization epochs \(E\);
identity matrix \(\mathbf I_d\)
\ENSURE DOL matrix \(\mathbf W\); classifier \(g\)

\medskip
\STATE \textbf{Moment update}
\STATE \(\mathcal M_t\leftarrow\mathcal M_{t-1}\)
\FORALL{\(c\in\mathcal C_t^{\mathrm{new}}\)}
    \STATE Extract
    \(\mathcal X_c=\{f_\theta(I):(I,c)\in\mathcal D_t\}\)
    \STATE Compute \((\mu_c,\Sigma_c)\) and append them to
    \(\mathcal M_t\)
\ENDFOR

\medskip
\STATE \textbf{Distribution optimization}
\STATE \(\mathbf W\leftarrow\mathbf I_d\)
\FOR{\(k=0\) to \(E-1\)}
    \STATE Compute
    \(\mu_c^z=\mathbf W\mu_c\) and
    \(\Sigma_c^z=\mathbf W\Sigma_c\mathbf W^\top\)
    for all \(c\in\mathcal C_{1:t}\)
    \STATE Compute \(R_{ij}^z\) for all
    \((i,j)\in\mathcal P_t\)
    \STATE
    \(\mathcal L_{\mathrm{sep}}
    \leftarrow
    |\mathcal P_t|^{-1}
    \sum_{(i,j)\in\mathcal P_t}\exp(-R_{ij}^z)\)
    \STATE Update \(\mathbf W\) using Adam
\ENDFOR

\medskip
\STATE \textbf{Discriminant readout}
\STATE Build \(g\) from \(\{(\mathbf W\mu_c,\mathbf W\Sigma_c\mathbf W^\top):c\in\mathcal C_{1:t}\}\)

\RETURN \(\mathbf W,\;g\)
\end{algorithmic}
\end{algorithm}

\subsection{Moment-Closed Distribution Optimization}

Following the distribution-level view in Figure~1, we introduce a shared linear Distribution Optimization Layer (DOL), where \(\mathbf W\) is shared by all seen classes. A linear transformation allows its effect on the retained first- and second-order moments to be computed exactly:
\begin{equation}
\mathbf z=\mathbf W\mathbf x,\qquad
\mu_c^z=\mathbf W\mu_c,\qquad
\Sigma_c^z=\mathbf W\Sigma_c\mathbf W^\top .
\label{eq:moment_transport}
\end{equation}
Thus, the DOL can be optimized jointly over old and new classes using only their retained moments, without revisiting historical samples or assuming a particular distribution family.

\subsection{Hard-Pair Separation Objective}

\paragraph{Pairwise separability.}
For a noncollapsed class pair \((i,j)\), let \(\mathbf d_{ij}^z=\mu_i^z-\mu_j^z\) denote the transformed mean difference and \(\mathbf u_{ij}^z=\mathbf d_{ij}^z/\|\mathbf d_{ij}^z\|_2\) its unit direction. 
We measure the directional spread of class \(c\) by
\(r_{c,ij}^z=
\sqrt{(\mathbf u_{ij}^z)^\top
\Sigma_c^z\mathbf u_{ij}^z}\).
The pairwise separability score is defined as
\begin{equation}
R_{ij}^z=
\frac{\|\mathbf d_{ij}^z\|_2^2}
{\alpha^2
\bigl(r_{i,ij}^z+r_{j,ij}^z\bigr)^2+\epsilon},
\label{eq:separability}
\end{equation}
where \(\alpha>0\) controls the relative scale of the directional spread and \(\epsilon>0\) provides numerical stability. 
As illustrated in Figure~1, the numerator measures the transformed mean margin, whereas the denominator captures the combined class spread along the same direction. 
A larger \(R_{ij}^z\) therefore indicates stronger separation relative to directional uncertainty.

\paragraph{Directional risk interpretation.}
Under the normalized directional sub-Gaussian condition detailed and generalized in the appendix, the balanced error of a threshold classifier along
\(\mathbf u_{ij}^z\) satisfies
\begin{equation}
\mathcal E_{ij}^{\mathrm{dir}}(\mathbf W)
\le
\exp\left(
-\frac{\alpha^2}{2}R_{ij}^z
\right).
\label{eq:directional_risk}
\end{equation}
Hence, \(R_{ij}^z\) provides a moment-computable certificate of directional pairwise discriminability. The complete derivation, general tail calibration, and degenerate cases are provided in the appendix.

\paragraph{Separation loss.}
Let \(\mathcal P_t=\{(i,j):i<j,\ i,j\in\mathcal C_{1:t}\}\) denote the set of unordered pairs among all seen classes. 
We optimize the DOL by minimizing
\begin{equation}
\mathcal L_{\mathrm{sep}}
=
\frac{1}{|\mathcal P_t|}
\sum_{(i,j)\in\mathcal P_t}
\exp(-R_{ij}^z).
\label{eq:separation_loss}
\end{equation}
Each pair contributes \(\exp(-R_{ij}^z)\) to the objective, and its gradient with respect to \(\mathbf W\) takes the form \(-\exp(-R_{ij}^z)\nabla_{\mathbf W}R_{ij}^z\). 
Hence, the exponential term acts as a separability-dependent multiplier on each pairwise gradient. 
For two pairs with scores \(R_a^z<R_b^z\), their scalar weights differ by a factor of \(\exp(R_b^z-R_a^z)\), so even a moderate separability gap causes the harder pair to receive substantially greater emphasis. 
Conversely, the contributions of already well-separated pairs decay rapidly, limiting unnecessary changes to the geometry of these pairs.
The optimization therefore concentrates on the lower tail of pairwise separability rather than assigning equal emphasis to all pairs.
Moreover, the negative logarithm of the objective yields a log-sum-exp form that provides a smooth approximation to the minimum pairwise separability.
The formal characterization is provided in the appendix.

\subsection{Closed-Form GDA Readout}

After optimizing the DOL, we construct a shared-covariance Gaussian discriminant classifier directly from the transformed moments. 
Let \(C=|\mathcal C_{1:t}|\) and let the class-balanced shared covariance be
\(\bar{\Sigma}^z=
C^{-1}\sum_{c\in\mathcal C_{1:t}}\Sigma_c^z\).
We apply Tikhonov regularization,
\(\bar{\Sigma}_{\mathrm{reg}}^z
=\bar{\Sigma}^z+\epsilon_{\mathrm{GDA}}\mathbf I_d\),
where \(\epsilon_{\mathrm{GDA}}=10^{-4}\), and compute the shrinkage precision matrix
\begin{equation}
\mathbf Q
=
d\left(
C\bar{\Sigma}_{\mathrm{reg}}^z
+
\mathrm{tr}(\bar{\Sigma}^z)\mathbf I_d
\right)^\dagger ,
\label{eq:gda_precision}
\end{equation}
where \((\cdot)^\dagger\) denotes the Moore--Penrose pseudoinverse.

An unregularized full-rank shared-covariance GDA classifier is invariant under an invertible linear transformation when its means and covariance are transformed consistently. 
Here, however, the isotropic regularization and shrinkage terms are defined in the transformed coordinate system and do not transform covariantly with \(\mathbf W\). 
Consequently, the resulting GDA readout is generally not invariant under the learned transformation, allowing the DOL-optimized distribution geometry to affect the final classifier.

Under the shared-covariance Gaussian model, the score for class \(c\) is
\begin{equation}
s_c(\mathbf z)
=
\mathbf z^\top\mathbf Q\mu_c^z
-\frac{1}{2}
(\mu_c^z)^\top\mathbf Q\mu_c^z
+\log\pi_c .
\label{eq:gda_score}
\end{equation}
We use the uniform prior \(\pi_c=1/C\), whose logarithm is constant across classes. At inference, the frozen feature is transformed by the learned DOL, and the class with the highest GDA score is predicted.
The classifier is obtained entirely from the optimized moments and requires no additional training.

\section{Experiments}

\subsection{Experimental Setup}

We follow the experimental protocol used by recent PTM-based CIL
methods~\cite{zhou2025learning,zhou2025engine,li2026bofa}, including benchmark datasets, task splits, class orders, pre-trained weights, and evaluation metrics to ensure a fair comparison. 

\paragraph{Dataset settings and metrics.}
We evaluate on nine standard CIL benchmarks:
CIFAR-100~\cite{krizhevsky2009learning},
FGVC-Aircraft~\cite{maji2013fine},
Stanford Cars~\cite{krause2013collecting},
Food-101~\cite{bossard2014food},
UCF-101~\cite{soomro2012ucf101},
CUB-200~\cite{wah2011caltech},
ObjectNet~\cite{barbu2019objectnet},
ImageNet-R~\cite{hendrycks2021many}, and
SUN-397~\cite{xiao2010sun}, abbreviated as CIFAR, Air., Cars,
Food, UCF, CUB, ObjNet, Img-R, and SUN, respectively.
Following the standard PTM-based CIL protocol, we use 100 classes for CIFAR, Air., Cars, Food, and UCF; 200 classes for CUB, ObjNet, and Img-R; and 300 classes for SUN.
Each benchmark is evaluated under a base-from-zero setting and a base-with-initial-classes setting. 
Specifically, the 100-class benchmarks use B0 Inc10 and B50 Inc10, the 200-class benchmarks use B0 Inc20 and B100 Inc20, and SUN uses B0 Inc30 and B150 Inc30.
Here, \(Bm\) Inc\(n\) denotes a split with \(m\) initial base classes and \(n\) new classes introduced at each incremental task. 
We use \(B^\ast\) as a collective shorthand for B50, B100, or B150, depending on the benchmark.

\begin{table*}[t]
\centering
\scriptsize
\setlength{\tabcolsep}{1.25pt}
\renewcommand{\arraystretch}{1.03}
\begin{tabular*}{\textwidth}{@{\extracolsep{\fill}}llc*{12}{c}@{}}
\toprule
& & & \multicolumn{4}{c}{Air.} & \multicolumn{4}{c}{CIFAR} & \multicolumn{4}{c}{Cars} \\
\multicolumn{1}{c}{Method} & \multicolumn{1}{c}{Venue} & Ex.
& \multicolumn{2}{c}{B0 Inc10} & \multicolumn{2}{c}{B50 Inc10}
& \multicolumn{2}{c}{B0 Inc10} & \multicolumn{2}{c}{B50 Inc10}
& \multicolumn{2}{c}{B0 Inc10} & \multicolumn{2}{c}{B50 Inc10} \\
& &
& $\bar{\mathcal A}$ & $\mathcal A_B$
& $\bar{\mathcal A}$ & $\mathcal A_B$
& $\bar{\mathcal A}$ & $\mathcal A_B$
& $\bar{\mathcal A}$ & $\mathcal A_B$
& $\bar{\mathcal A}$ & $\mathcal A_B$
& $\bar{\mathcal A}$ & $\mathcal A_B$ \\
\midrule
Finetune
& \multicolumn{1}{c}{--} & \xmark
& 3.16 & 0.96 & 1.72 & 1.05
& 7.84 & 4.44 & 5.30 & 2.46
& 3.14 & 1.10 & 1.54 & 1.13 \\
ZS-CLIP
& ICML'21 & \xmark
& 26.73 & 17.28 & 21.89 & 17.28
& 81.81 & 71.38 & 76.49 & 71.38
& 82.90 & 76.73 & 78.74 & 76.73 \\
MEMO
& ICLR'23 & \cmark
& 42.24 & 25.41 & 38.16 & 27.75
& 84.67 & 74.98 & 80.75 & 75.34
& 88.23 & 81.31 & 84.90 & 81.83 \\
RAPF
& ECCV'24 & \xmark
& 50.38 & 23.61 & 40.47 & 25.44
& 86.14 & 78.04 & 82.17 & 77.93
& 82.89 & 62.85 & 75.87 & 63.19 \\
KLDA
& AAAI'25 & \xmark
& 59.20 & 48.66 & 52.97 & 48.66
& 84.46 & 76.80 & 80.49 & 76.80
& 92.20 & 87.14 & 89.19 & 87.14 \\
ENGINE
& ICCV'25 & \xmark
& \third{69.69} & \third{58.69} & \second{64.38} & \third{59.02}
& \second{86.92} & \third{79.22} & \third{83.15} & \third{79.47}
& \third{94.14} & \third{90.08} & \third{91.61} & \third{90.03} \\
BOFA
& AAAI'26 & \xmark
& \second{69.94} & \best{59.67} & \best{65.34} & \best{60.47}
& \third{86.41} & \second{79.48} & \second{83.68} & \second{80.12}
& \best{94.45} & \second{90.45} & \best{92.30} & \best{90.91} \\
\midrule
MODO
& Ours & \xmark
& \best{70.13} & \second{59.56} & \third{63.69} & \second{59.56}
& \best{87.85} & \best{81.34} & \best{84.42} & \best{81.34}
& \second{94.30} & \best{90.74} & \second{92.12} & \second{90.74} \\
\midrule[0.8pt]

& & & \multicolumn{4}{c}{Img-R} & \multicolumn{4}{c}{CUB} & \multicolumn{4}{c}{UCF} \\
\multicolumn{1}{c}{Method} & \multicolumn{1}{c}{Venue} & Ex.
& \multicolumn{2}{c}{B0 Inc20} & \multicolumn{2}{c}{B100 Inc20}
& \multicolumn{2}{c}{B0 Inc20} & \multicolumn{2}{c}{B100 Inc20}
& \multicolumn{2}{c}{B0 Inc10} & \multicolumn{2}{c}{B50 Inc10} \\
& &
& $\bar{\mathcal A}$ & $\mathcal A_B$
& $\bar{\mathcal A}$ & $\mathcal A_B$
& $\bar{\mathcal A}$ & $\mathcal A_B$
& $\bar{\mathcal A}$ & $\mathcal A_B$
& $\bar{\mathcal A}$ & $\mathcal A_B$
& $\bar{\mathcal A}$ & $\mathcal A_B$ \\
\midrule
Finetune
& \multicolumn{1}{c}{--} & \xmark
& 1.37 & 0.43 & 1.01 & 0.88
& 2.06 & 0.64 & 0.56 & 0.47
& 4.51 & 1.59 & 1.21 & 0.80 \\
ZS-CLIP
& ICML'21 & \xmark
& 83.50 & 77.32 & 79.72 & 77.32
& 74.21 & 63.06 & 67.84 & 63.06
& 75.88 & 67.79 & 71.68 & 67.79 \\
MEMO
& ICLR'23 & \cmark
& 80.00 & 74.07 & 76.72 & 73.95
& 77.32 & 65.69 & 72.88 & 66.41
& 84.02 & 74.08 & 82.58 & 75.48 \\
RAPF
& ECCV'24 & \xmark
& 81.26 & 70.48 & 76.10 & 70.23
& 79.09 & 62.77 & 72.82 & 62.93
& 92.28 & 80.33 & 90.31 & 81.55 \\
KLDA
& AAAI'25 & \xmark
& 80.38 & 73.95 & 76.14 & 73.95
& 83.90 & 77.65 & 80.00 & 77.65
& 90.79 & 85.94 & 88.54 & 85.94 \\
ENGINE
& ICCV'25 & \xmark
& \best{86.22} & \second{80.37} & \best{83.63} & \best{80.98}
& \third{86.65} & \third{80.20} & \third{82.59} & \third{79.30}
& \second{94.35} & \second{90.03} & \second{92.51} & \second{89.58} \\
BOFA
& AAAI'26 & \xmark
& \third{85.39} & \third{79.73} & \third{81.72} & \third{79.83}
& \second{87.03} & \second{80.75} & \second{83.13} & \second{80.87}
& \third{93.22} & \third{88.08} & \third{92.01} & \third{88.23} \\
\midrule
MODO
& Ours & \xmark
& \second{85.74} & \best{80.43} & \second{82.39} & \second{80.43}
& \best{87.53} & \best{81.51} & \best{84.27} & \best{81.51}
& \best{95.69} & \best{92.38} & \best{94.07} & \best{92.38} \\
\midrule[0.8pt]

& & & \multicolumn{4}{c}{SUN} & \multicolumn{4}{c}{Food} & \multicolumn{4}{c}{ObjNet} \\
\multicolumn{1}{c}{Method} & \multicolumn{1}{c}{Venue} & Ex.
& \multicolumn{2}{c}{B0 Inc30} & \multicolumn{2}{c}{B150 Inc30}
& \multicolumn{2}{c}{B0 Inc10} & \multicolumn{2}{c}{B50 Inc10}
& \multicolumn{2}{c}{B0 Inc20} & \multicolumn{2}{c}{B100 Inc20} \\
& &
& $\bar{\mathcal A}$ & $\mathcal A_B$
& $\bar{\mathcal A}$ & $\mathcal A_B$
& $\bar{\mathcal A}$ & $\mathcal A_B$
& $\bar{\mathcal A}$ & $\mathcal A_B$
& $\bar{\mathcal A}$ & $\mathcal A_B$
& $\bar{\mathcal A}$ & $\mathcal A_B$ \\
\midrule
Finetune
& \multicolumn{1}{c}{--} & \xmark
& 4.51 & 1.59 & 0.78 & 0.72
& 3.49 & 1.71 & 2.14 & 1.52
& 1.34 & 0.47 & 0.69 & 0.54 \\
ZS-CLIP
& ICML'21 & \xmark
& 79.45 & 72.14 & 74.98 & 72.14
& 87.87 & 81.99 & 84.79 & 81.99
& 38.43 & 26.43 & 31.11 & 26.43 \\
MEMO
& ICLR'23 & \cmark
& 81.48 & 73.45 & 78.00 & 73.87
& \third{89.18} & 82.85 & \third{86.50} & 83.08
& 46.98 & 33.37 & 41.62 & 34.67 \\
RAPF
& ECCV'24 & \xmark
& 82.13 & 72.47 & 78.04 & 73.10
& 88.57 & 81.15 & 85.53 & 81.17
& 48.67 & 27.43 & 39.28 & 28.73 \\
KLDA
& AAAI'25 & \xmark
& 82.56 & 76.00 & 79.03 & 76.00
& 87.81 & 81.63 & 84.72 & 81.63
& 52.12 & 40.30 & 45.18 & 40.30 \\
ENGINE
& ICCV'25 & \xmark
& \second{85.04} & \second{78.54} & \third{81.57} & \third{78.45}
& \second{89.81} & \second{83.89} & \second{86.89} & \second{83.94}
& \third{59.11} & \third{45.19} & \third{51.32} & \third{44.99} \\
BOFA
& AAAI'26 & \xmark
& \third{84.89} & \third{78.24} & \best{82.34} & \best{79.25}
& 89.04 & \third{83.05} & 86.28 & \third{83.72}
& \second{59.47} & \second{47.16} & \second{52.39} & \second{47.31} \\
\midrule
MODO
& Ours & \xmark
& \best{85.22} & \best{78.94} & \second{81.82} & \second{78.94}
& \best{90.00} & \best{84.40} & \best{87.19} & \best{84.40}
& \best{59.89} & \best{47.87} & \best{53.04} & \best{47.87} \\
\bottomrule
\end{tabular*}
\caption{Main comparison. Each cell reports \(\bar{\mathcal A}/\mathcal A_B\). The venue column gives the publication venue and year, and Ex. indicates whether old training exemplars are retained. Best, second-best, and third-best values are bolded, underlined, and italicized, respectively.}
\label{tab:main_comparison}
\end{table*}

We report average incremental accuracy
\(\bar{\mathcal A}
=\frac{1}{B}\sum_{b=1}^{B}\mathcal A_b\)
and final accuracy \(\mathcal A_B\), where \(\mathcal A_b\) is the
accuracy over all classes observed after task \(b\), and \(B\) is the
total number of tasks.

\paragraph{Training details and Baselines.}
Unless otherwise specified, MODO uses \(\alpha=1\) in the separability score, and the DOL is optimized for 15 epochs. 
All main experiments are conducted on an NVIDIA RTX 4090.
Further implementation details are provided in the appendix.

We compare with Finetune, ZS-CLIP~\cite{radford2021clip}, MEMO~\cite{zhou2023model}, RAPF~\cite{huang2024rapf}, KLDA~\cite{momeni2025klda}, ENGINE~\cite{zhou2025engine}, and BOFA~\cite{li2026bofa}. 
Results for prior methods are from~\cite{zhou2025learning,zhou2025engine,li2026bofa}, and KLDA is reproduced under the same protocol. 
Unless otherwise specified, all experiments use CLIP ViT-B/16~\cite{ilharco2021openclip,radford2021clip} as the default visual encoder.

\begin{table*}[ht]
\centering
\scriptsize
\setlength{\tabcolsep}{1.5pt}
\renewcommand{\arraystretch}{1.05}
\begin{tabular*}{\textwidth}{@{\extracolsep{\fill}}ll*{9}{c}@{}}
\toprule
Base & Variant
& Air. & CIFAR & Cars & Img-R & CUB & UCF & SUN & Food & ObjNet \\
\midrule
& DOL+GDA
& \best{70.13/59.56}
& \best{87.85/81.34}
& \best{94.30/90.74}
& \best{85.74/80.43}
& \best{87.53/81.51}
& \best{95.69/92.38}
& \best{85.22/78.94}
& \best{90.00/84.40}
& \best{59.89/47.87} \\

& GDA
& 64.64/55.69
& 85.84/79.14
& 93.68/89.74
& 83.92/78.93
& 86.22/80.75
& 92.31/88.10
& 84.02/77.99
& 88.73/83.19
& 57.23/\second{46.26} \\

\(B0\) & DOL+Proto
& \second{68.87/58.33}
& \second{87.51/80.76}
& \second{94.11/90.50}
& \second{85.38/79.87}
& \second{86.70/80.96}
& \second{95.30/91.93}
& \second{84.91/78.69}
& \second{89.84/84.27}
& \second{58.34}/45.73 \\

& LDA
& 59.66/55.60
& 84.51/77.88
& 91.83/87.88
& 81.43/76.85
& 79.82/75.78
& 93.53/90.00
& 83.73/77.56
& 84.71/79.29
& 53.07/43.23 \\
\cmidrule{2-11}

& Proto
& 58.48/47.94
& 84.15/76.63
& 92.11/86.97
& 81.13/74.55
& 83.83/77.52
& 90.41/85.79
& 82.15/75.60
& 87.89/81.70
& 52.05/40.13 \\

\midrule
& DOL+GDA
& \best{63.69/59.56}
& \best{84.42/81.34}
& \best{92.12/90.74}
& \best{82.39/80.43}
& \best{84.27/81.51}
& \best{94.07/92.38}
& \best{81.82/78.94}
& \best{87.19/84.40}
& \best{53.04/47.87} \\

& GDA
& 58.93/55.69
& 82.29/79.14
& 91.22/89.74
& 80.72/78.93
& 82.57/80.75
& 90.38/88.10
& 80.74/77.99
& 85.88/83.19
& 51.08/\second{46.26} \\

\(B^\ast\) & DOL+Proto
& \second{62.53/58.33}
& \second{83.96/80.76}
& \second{91.74/90.50}
& \second{81.94/79.87}
& \second{83.53/80.96}
& \second{93.54/91.93}
& \second{81.55/78.69}
& \second{86.96/84.27}
& \second{51.14}/45.73 \\

& LDA
& 57.40/55.63
& 80.72/77.86
& 89.37/87.85
& 78.30/76.88
& 77.47/76.04
& 92.14/90.00
& 80.31/77.66
& 81.83/79.27
& 47.41/43.30 \\
\cmidrule{2-11}

& Proto
& 52.16/47.94
& 80.20/76.63
& 89.05/86.97
& 76.92/74.55
& 79.77/77.52
& 88.08/85.79
& 78.65/75.60
& 84.78/81.70
& 45.11/40.13 \\
\bottomrule
\end{tabular*}
\caption{Component analysis of MODO. Each cell reports \(\bar{\mathcal A}/\mathcal A_B\). \(B0\) denotes base-from-zero settings, and \(B^\ast\) denotes base-with-initial-classes settings. Proto is the prototype readout on raw frozen features. DOL+GDA corresponds to MODO. Best values are bolded, and second-best values are underlined.}
\label{tab:component_analysis}
\end{table*}

\subsection{Main Comparison}

We first evaluate the overall performance of MODO under the standard PTM-based CIL protocol.  
MODO achieves the best average incremental accuracy in 12 settings and the best final accuracy in 13 settings, while ranking within the top three in every setting. 
These results show that moment-level distribution optimization can match or outperform recent adaptation-heavy methods without storing old images or updating the backbone.
The gains over KLDA further show that optimizing retained moments before classification provides additional benefits beyond applying a statistical readout directly to frozen features.

\subsection{Further Analysis}

\paragraph{Component Analysis.}
To isolate the contributions of distribution optimization and the final readout, Table~\ref{tab:component_analysis} compares Proto, GDA, LDA, DOL+Proto, and DOL+GDA. Proto is the prototype readout on raw frozen features, equivalent to SimpleCIL~\cite{zhou2025revisiting}.
GDA constructs the same shared-covariance readout as MODO directly from the raw moments, while LDA provides a global scatter-based linear baseline. 
DOL+Proto and DOL+GDA apply DOL before the corresponding readouts, with DOL+GDA representing the complete MODO configuration.

GDA and DOL+Proto both outperform Proto in every reported setting, showing that covariance-aware readout and moment-level distribution optimization provide complementary gains.
DOL+GDA performs best among the variants in all settings. Its consistent advantage over LDA further supports optimizing difficult pairwise geometry rather than relying on a global scatter criterion.

\begin{figure}[ht]
\centering

\begin{minipage}[t]{0.495\columnwidth}
    \centering
    \includegraphics[width=0.98\linewidth]{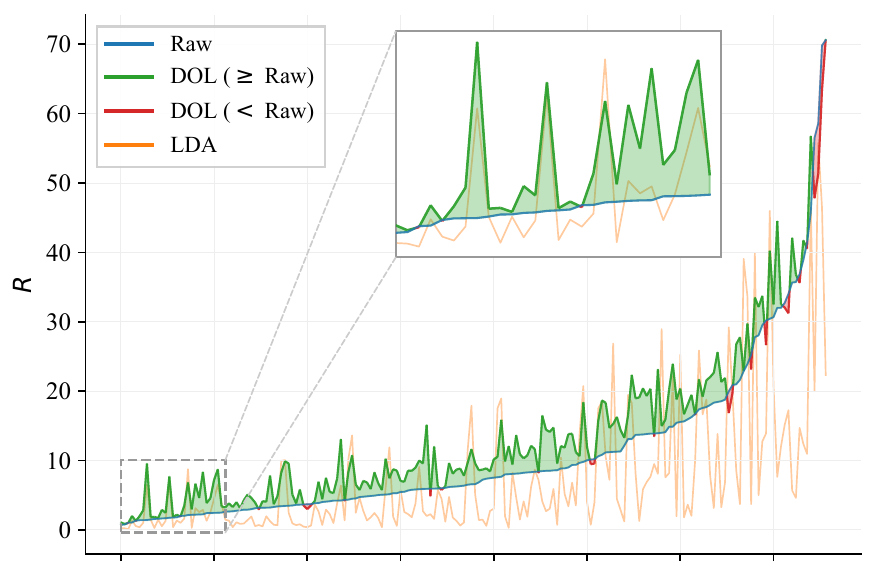}\\[-0.8mm]
    {\footnotesize (a) Air.}
\end{minipage}
\hfill
\begin{minipage}[t]{0.495\columnwidth}
    \centering
    \includegraphics[width=0.98\linewidth]{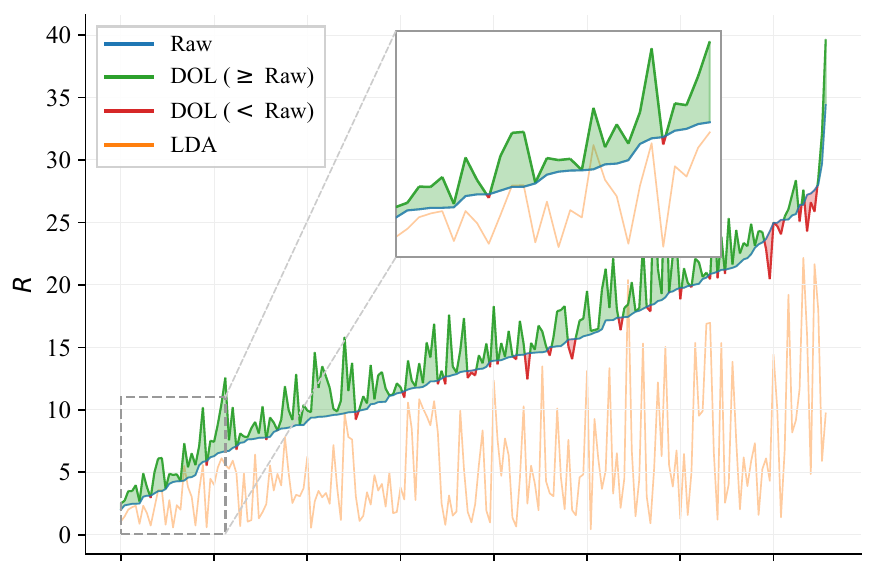}\\[-0.8mm]
    {\footnotesize (b) CIFAR}
\end{minipage}

\vspace{1.2mm}

\begin{minipage}[t]{0.495\columnwidth}
    \centering
    \includegraphics[width=0.98\linewidth]{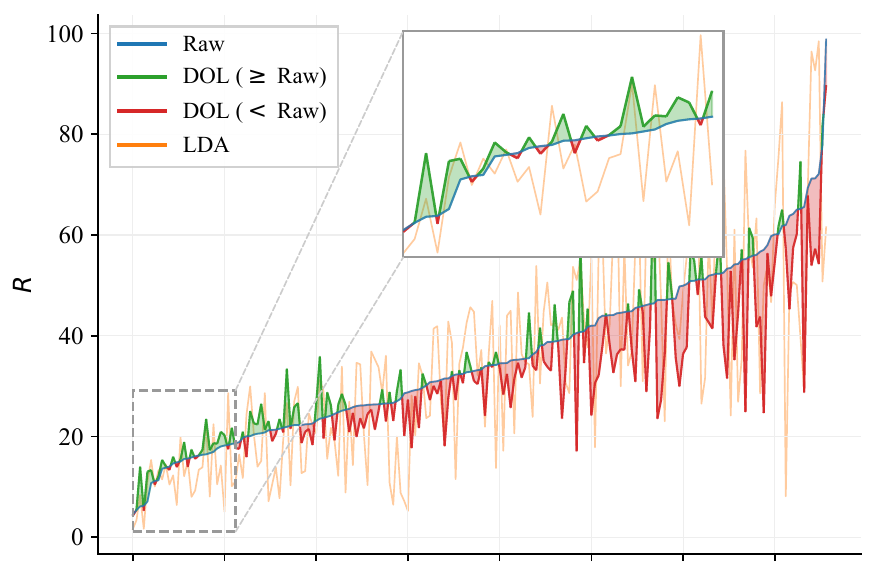}\\[-0.8mm]
    {\footnotesize (c) Cars}
\end{minipage}
\hfill
\begin{minipage}[t]{0.495\columnwidth}
    \centering
    \includegraphics[width=0.98\linewidth]{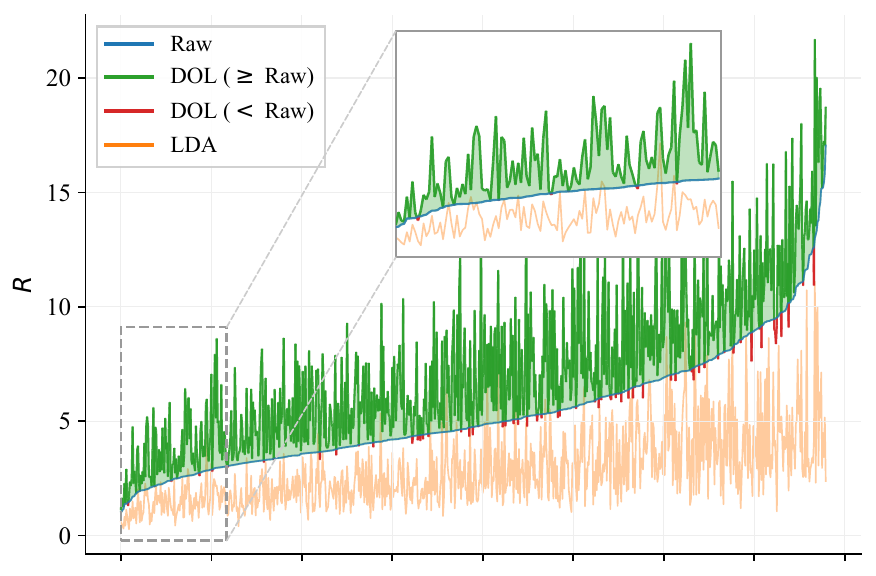}\\[-0.8mm]
    {\footnotesize (d) ObjNet}
\end{minipage}

\caption{Hard-pair separability analysis at the second incremental task under the corresponding base-from-zero setting. Class pairs are sorted by raw \(R\) in ascending order.}
\label{fig:r_analysis_four}
\end{figure}

\begin{table}[ht]
\centering
\scriptsize
\setlength{\tabcolsep}{2.5pt}
\begin{tabular*}{\columnwidth}{@{\extracolsep{\fill}}lcccccc@{}}
\toprule
\multirow{2}{*}{Dataset}
& \multicolumn{3}{c}{Top-10\%} 
& \multicolumn{3}{c}{Top-20\%} \\
\cmidrule(lr){2-4}\cmidrule(lr){5-7}
& Proto & DOL+P & DOL+G 
& Proto & DOL+P & DOL+G \\
\midrule
Air.  
& 272/65 & 183/45 & 135/37 
& 352/93 & 210/60 & 153/50 \\
CIFAR 
& 213/93 & 148/72 & 139/68 
& 269/126 & 197/99 & 182/91 \\
Cars
& 25/11 & 19/9 & 17/7 
& 28/13 & 20/10 & 18/9 \\
ObjNet 
& 115/53 & 92/47 & 78/42 
& 174/85 & 134/75 & 116/67 \\
\bottomrule
\end{tabular*}
\caption{Prediction-level confusion among the hardest class pairs at the second incremental task under the corresponding base-from-zero setting. 
The hardest pairs are selected using the lowest raw \(R\) values. 
Each entry reports confused test samples / confused class pairs. 
DOL+P and DOL+G denote DOL+Proto and DOL+GDA, respectively.}
\label{tab:hard_pair_confusion}
\label{tab:hardpair_confusion_main}
\end{table}

\paragraph{Hard-Pair Separability and Confusion Analysis.}
To examine whether the DOL improves the separability of locally difficult class pairs across different benchmarks, we analyze both moment-level separability and prediction-level confusion on Air., CIFAR, Cars, and ObjNet.
For each benchmark, class pairs are sorted by their raw \(R\) values at the second incremental task under the corresponding base-from-zero setting: B0 Inc10 for Air., CIFAR, and Cars, and B0 Inc20 for ObjNet.
Since a smaller \(R\) indicates lower separability, the left side of each plot in Figure~\ref{fig:r_analysis_four} corresponds to the hardest class pairs.

Across all four benchmarks, the DOL consistently raises the separability scores in the low-\(R\) region, showing that its improvements concentrate on pairs that are poorly separated in the frozen feature space.
In contrast, LDA produces weaker and less stable changes, and can reduce the separability of some pairs. 
This difference is consistent with the design of the proposed objective: the DOL places greater optimization emphasis on the lower tail of pairwise separability, whereas LDA is driven by a global scatter criterion.

Table~\ref{tab:hard_pair_confusion} further evaluates whether these geometric changes translate into fewer prediction errors. 
We select the hardest 10\% and 20\% of class pairs according to their raw \(R\) values and report both the number of confused test samples and the number of confused class pairs. 
DOL+Proto reduces both quantities relative to Proto for every benchmark and hard-pair range, while DOL+GDA yields the lowest confusion counts in all reported cases. 
Together, the moment-level and prediction-level results show that improving hard-pair separability is consistently associated with fewer pairwise confusions. 
Complete analyses for the remaining five benchmarks are provided in the appendix.

\begin{figure}[ht]
\centering
\begin{minipage}{0.49\columnwidth}
\centering
\includegraphics[width=\linewidth]{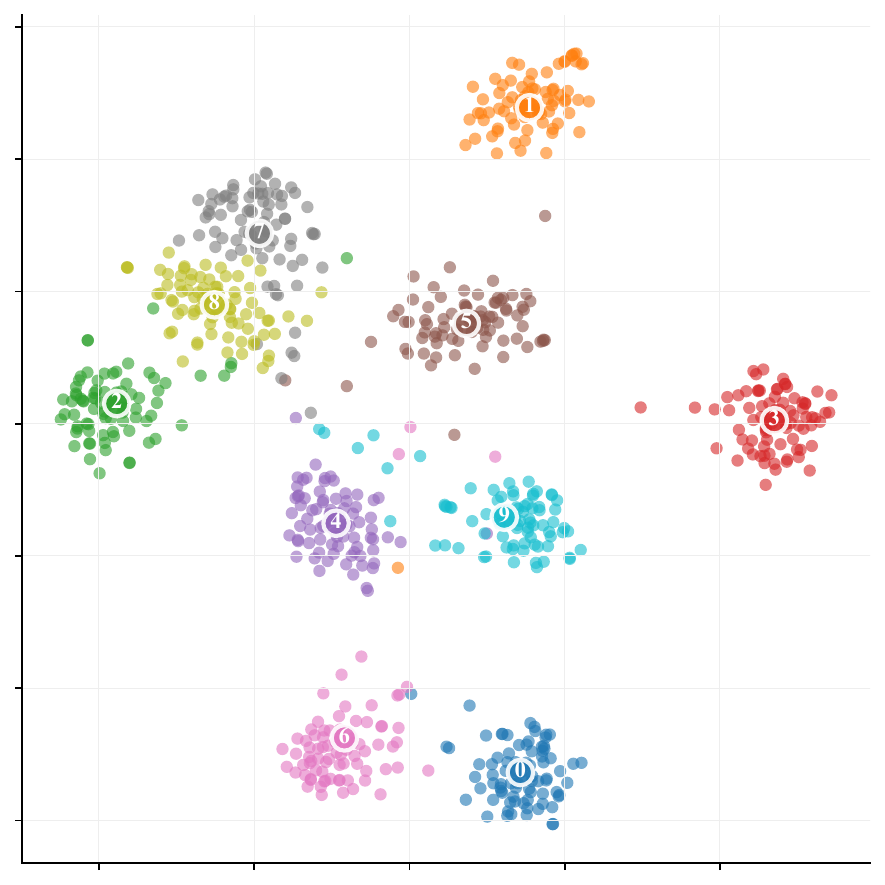}\\[-1pt]
{\footnotesize (a) Raw CLIP}
\end{minipage}
\hfill
\begin{minipage}{0.49\columnwidth}
\centering
\includegraphics[width=\linewidth]{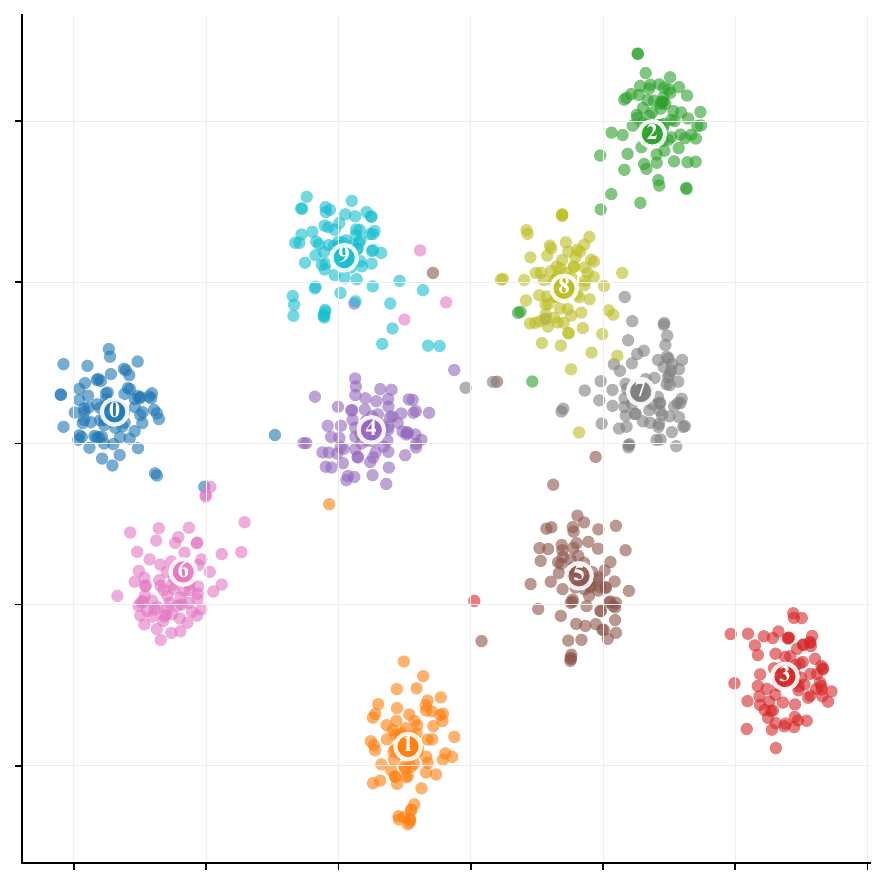}\\[-1pt]
{\footnotesize (b) DOL-optimized}
\end{minipage}
\caption{t-SNE visualization on CIFAR using test features from the second task under the B0 Inc5 setting.}
\label{fig:tsne_visualization}
\end{figure}

\paragraph{Distribution Visualization.}
To inspect how DOL changes the feature geometry, we visualize raw and DOL-optimized CIFAR test features after the second incremental task under the B0 Inc5 setting. 
As shown in Figure~\ref{fig:tsne_visualization}, raw features contain locally entangled regions, such as classes 7 and 8. 
The DOL-optimized t-SNE embedding suggests reduced local entanglement while preserving broad class separation. 
This qualitative result illustrates the distributional effect of MODO: it reshapes the feature geometry before classification, rather than only changing the final readout.

\paragraph{Effect of Pre-Trained Visual Backbones.}
To examine whether MODO relies on a specific frozen encoder, we evaluate it with different pre-trained visual backbones in Table~\ref{tab:visual_encoder}. 
MODO consistently improves over Proto across the tested CLIP~\cite{ilharco2021openclip} and DINOv2~\cite{oquab2023dinov2} backbones.
Since MODO only optimizes class moments and does not use text prompts or language descriptors, its gains are not tied to CLIP-style text-image alignment. 
These results show that MODO can improve class geometry across different frozen visual feature spaces.

\begin{table}[t]
\centering
\scriptsize
\setlength{\tabcolsep}{2.6pt}
\renewcommand{\arraystretch}{1.08}
\begin{tabular*}{\columnwidth}{@{\extracolsep{\fill}}llccc@{}}
\toprule
Backbone & Method & Cars & CIFAR & Air. \\
\midrule



\multirow{2}{*}{CLIP ViT-L/14}
& Proto
& 95.36/92.73
& 87.66/81.41
& 75.72/66.43 \\
& MODO
& \best{95.94/94.12}
& \best{90.67/85.48}
& \best{82.63/74.44} \\

\cmidrule(lr){2-5}

\multirow{2}{*}{DINOv2 ViT-B/14}
& Proto
& 69.62/57.38
& 91.83/87.40
& 44.44/35.97 \\
& MODO
& \best{89.04/82.81}
& \best{93.29/89.66}
& \best{79.38/71.59} \\

\cmidrule(lr){2-5}

\multirow{2}{*}{DINOv2 ViT-L/14}
& Proto
& 70.87/58.49
& 93.32/89.78
& 36.92/30.03 \\
& MODO
& \best{90.53/84.64}
& \best{94.75/91.80}
& \best{80.12/71.77} \\

\bottomrule
\end{tabular*}
\caption{Effect of pre-trained visual encoders under the B0 Inc10 setting. Each cell reports \(\bar{\mathcal A}/\mathcal A_B\).}
\label{tab:visual_encoder}
\end{table}

\begin{figure}[t]
\centering
\includegraphics[width=1\columnwidth]{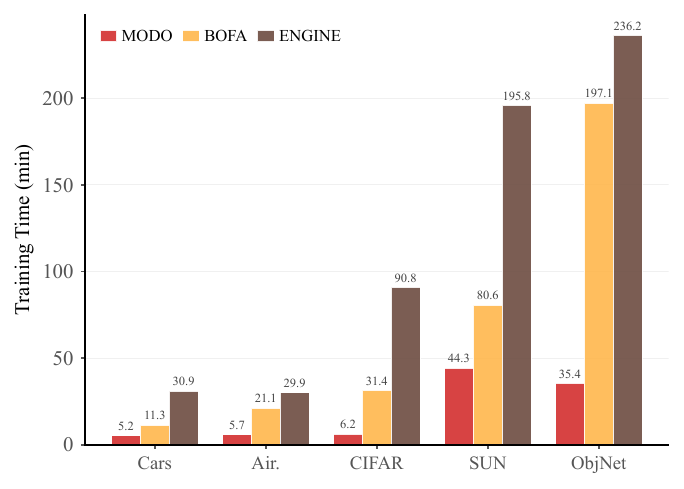}
\caption{Training-time comparison on representative subsets under the base-with-initial-classes setting. 
All methods are measured under the same experimental environment.
}
\label{fig:training_time}
\end{figure}

\paragraph{Training Efficiency and Storage Analysis.}
We finally analyze the training efficiency, model-side parameters, and
persistent storage of MODO to characterize its cost profile. As shown
in Figure~\ref{fig:training_time}, MODO substantially reduces training
time across representative benchmarks of different scales compared
with BOFA and ENGINE. This efficiency comes from extracting
current-task features only once, optimizing the DOL from retained
moments rather than image mini-batches, and constructing the GDA
readout in closed form.

MODO retains only one current DOL and does not accumulate
task-specific transformation modules. For CLIP ViT-B/16, it optimizes
262K model-side parameters, compared with 426K and 525K per task for
BOFA and ENGINE, respectively. Consequently, MODO's model-side storage
remains fixed across tasks, whereas the competing methods accumulate
task-specific parameters.

The main persistent cost of MODO is its moment memory. Storing one
mean vector and one full covariance matrix for each of \(C\) classes
requires \(O(C(d^2+d))\) space, amounting to roughly 100 MB in float32
for \(d=512\) and \(C=100\). This exceeds prototype-only storage
\(O(Cd)\). BOFA and ENGINE also retain covariance-based statistics for
their GDA readouts, requiring \(O(T(d_{\mathrm G}^2+d_{\mathrm G}))\)
task-level storage, or roughly 24 MB for \(d_{\mathrm G}=768\) in a
10-task setting. Overall, MODO trades higher class-dependent
statistical memory for substantially lower training cost, fixed
model-side storage, and no accumulation of task-specific modules.
Detailed calculations are provided in the appendix.

\section{Conclusion}

We introduced MODO, an exemplar-free PTM-CIL framework that reshapes
the geometry of all seen classes through exact linear moment
propagation and a hard-pair-aware objective, and constructs a
regularized GDA readout from the optimized moments. Across nine
benchmarks and 18 incremental settings, MODO achieves the highest
macro-average performance on both metrics, improves hard-pair
separability, reduces prediction-level confusion, generalizes across
backbones, and substantially lowers training time without replay,
pseudo-feature sampling, backbone updates, or task-specific modules.
These results establish moment-level distribution optimization as an
effective and efficient alternative to sample-level adaptation.

\section*{Acknowledgments}
This work is partially supported by Scientific and Technological Innovation Platform Research Project of Guizhou Province ( CXPTXM[2025]024, SSYS(2026)013), National Natural Science Foundation of China (No. 62506089), Guizhou Province Youth Science and Technology Talent Project ([2024]317), Guizhou Provincial Basic Research Program (Natural Science) (Qiankehe Foundation MS[2026]080).

\bibliography{aaai2027}



\section*{Supplementary material}

# Supplementary Material

# MODO: Moment-Optimized Distribution Learning for Pre-Trained Model-Based Class-Incremental Learning

## Supplementary Overview

Section A provides detailed derivations and proofs for exact linear moment propagation, the directional pairwise-risk certificate, the soft worst-pair objective, the induced metric geometry, and the regularized GDA readout. Section B provides the implementation details and incremental evaluation protocols. Section C extends the main analysis with pairwise separability, objective ablations, class-wise gains, and prediction-level confusion. Section C.4 examines sensitivity to hyperparameters and class-order variation, while Section D analyzes the per-task optimization cost and persistent-storage trade-off.

## A Theoretical Derivations and Proofs

This section provides the derivations underlying the three design choices used in MODO: exact linear moment propagation, the margin-over-directional-spread score, and exponential aggregation over class pairs. We also clarify how the learned DOL interacts with the regularized GDA readout. The analysis does not introduce any additional training objective or model component. The probabilistic results below are stated for population class moments; the empirical means and covariances retained by the implementation are plug-in estimates of these quantities.

### A.1 Exact Linear Moment Propagation

At an incremental task, an old class is represented only by its retained mean and covariance. A transformation is therefore useful for old-class optimization only if its action on these statistics can be evaluated without recovering old samples.

**Proposition A.1** (Exact propagation of the first two moments)**.** *Let $X_c$ be a $d$-dimensional random feature vector with mean $\mu_c$ and covariance $\Sigma_c$. For the shared linear transformation $Z_c = \mathbf{W}X_c$,*

$$\mathrm{E}[Z_c] = \mathbf{W}\mu_c, \qquad \mathrm{Cov}(Z_c) = \mathbf{W}\Sigma_c\mathbf{W}^\top. \tag{S1}$$

*These identities hold for any class-conditional distribution with finite second moments.*

*Proof.* Linearity of expectation gives

$$\mathrm{E}[Z_c] = \mathrm{E}[\mathbf{W}X_c] = \mathbf{W}\mathrm{E}[X_c] = \mathbf{W}\mu_c. \tag{S2}$$

Using $Z_c - \mathrm{E}[Z_c] = \mathbf{W}(X_c - \mu_c)$, we further obtain

$$\mathrm{Cov}(Z_c) = \mathrm{E}\big[\mathbf{W}(X_c - \mu_c)(X_c - \mu_c)^\top\mathbf{W}^\top\big] \tag{S3}$$

$$= \mathbf{W}\Sigma_c\mathbf{W}^\top. \tag{S4}$$

No distributional assumption beyond the existence of the first two moments is required. $\square$

Proposition A.1 is the precise reason that old and new classes can participate in the same optimization. The identities are exact for population moments and, algebraically, for the retained empirical moments themselves; they do not introduce the additional Monte Carlo approximation incurred by replayed or pseudo-features.

The same guarantee is unavailable for a generic nonlinear mapping when only the first two input moments are retained. The following counterexample makes this limitation explicit.

**Proposition A.2** (First two moments are insufficient for generic nonlinear transformations)**.** *There exist two scalar random variables with identical means and variances but different output variances after the nonlinear transformation $T(x) = x^2$. Consequently, the first two moments of $T(X)$ cannot, in general, be recovered from only the first two moments of $X$.*

*Proof.* Let $X$ take values $-1$ and $1$ with equal probability. Let $X'$ take value $0$ with probability $2/3$ and values $-\sqrt{3}$ and $\sqrt{3}$ with probability $1/6$ each. Both variables satisfy

$$\mathrm{E}[X] = \mathrm{E}[X'] = 0, \qquad \mathrm{Var}(X) = \mathrm{Var}(X') = 1. \tag{S5}$$

However, $T(X) = 1$ almost surely, and hence $\mathrm{Var}(T(X)) = 0$. For $X'$,

$$\mathrm{E}[(X')^2] = 1, \qquad \mathrm{E}[(X')^4] = 3, \tag{S6}$$

which gives $\mathrm{Var}(T(X')) = 3 - 1 = 2$. Thus, identical first- and second-order input statistics do not determine the second-order output statistics of a nonlinear transformation. $\square$

This result does not claim that every nonlinear map is incompatible with moment memory. Rather, it shows why generic nonlinear or sample-dependent transformations do not provide the distribution-independent closure required by MODO.

### A.2 Derivation of the Directional Pairwise Risk Bound

Consider a transformed class pair $(i, j)$ and let

$$\mathbf{d}_{ij}^z = \mu_i^z - \mu_j^z. \tag{S7}$$

For $\mathbf{d}_{ij}^z \neq \mathbf{0}$, define

$$\mathbf{u}_{ij}^z = \frac{\mathbf{d}_{ij}^z}{\|\mathbf{d}_{ij}^z\|_2} \tag{S8}$$

and the one-dimensional projection $Y_c = (\mathbf{u}_{ij}^z)^\top Z_c$, with mean $m_c = (\mathbf{u}_{ij}^z)^\top \mu_c^z$ and standard deviation

$$\sigma_i = r_{i,ij}^z, \qquad \sigma_j = r_{j,ij}^z. \tag{S9}$$

By construction,

$$m_i - m_j = \|\mathbf{d}_{ij}^z\|_2 \triangleq \Delta_{ij}^z. \tag{S10}$$

For a collapsed pair with $\mathbf{d}_{ij}^z = \mathbf{0}$, we define $R_{ij}^z = 0$. With $\epsilon > 0$, this is the continuous extension of the score as the transformed mean gap approaches zero.

**Assumption A.3** (Covariance-calibrated directional sub–Gaussianity)**.** There exists a constant $\kappa \geq 1$ such that, for every class $c$, every $d$-dimensional vector $v$, and every scalar $\lambda$,

$$\mathrm{E} \exp\left(\lambda v^\top (X_c - \mu_c)\right) \leq \exp\left(\frac{\kappa^2 \lambda^2}{2} v^\top \Sigma_c v\right). \tag{S11}$$

The normalized case $\kappa = 1$ includes Gaussian class-conditional features. Allowing $\kappa > 1$ covers heavier, but still sub-Gaussian, directional tails. The parameter $\alpha$ controls the scale of the optimization score and can be used to align it with a chosen common tail calibration; the risk bound below retains $\kappa$ explicitly.

**Lemma A.4** (Preservation under the DOL)**.** *If Assumption A.3 holds for $X_c$, then it also holds for $Z_c = \mathbf{W}X_c$ with covariance $\Sigma_c^z = \mathbf{W}\Sigma_c\mathbf{W}^\top$ and the same constant $\kappa$.*

*Proof.* For any $v$,

$$\mathrm{E} \exp\left(\lambda v^\top (Z_c - \mu_c^z)\right) = \mathrm{E} \exp\left(\lambda (\mathbf{W}^\top v)^\top (X_c - \mu_c)\right) \tag{S12}$$

$$\leq \exp\left(\frac{\kappa^2 \lambda^2}{2} v^\top \mathbf{W}\Sigma_c\mathbf{W}^\top v\right), \tag{S13}$$

where the inequality follows from Assumption A.3 with direction $\mathbf{W}^\top v$. $\square$

**Proposition A.5** (Balanced directional confusion bound)**.** *Under Assumption A.3, consider the threshold*

$$\tau_{ij} = \frac{\sigma_j m_i + \sigma_i m_j}{\sigma_i + \sigma_j}, \tag{S14}$$

*where $\sigma_i > 0$ and $\sigma_j > 0$. The balanced error of the corresponding one-dimensional classifier satisfies*

$$\mathcal{E}_{ij}^{\mathrm{dir}}(\mathbf{W}) \leq \exp\left[-\frac{(\Delta_{ij}^z)^2}{2\kappa^2(\sigma_i + \sigma_j)^2}\right]. \tag{S15}$$

*Proof.* The threshold in Equation (S14) equalizes the two standardized margins because

$$\frac{m_i - \tau_{ij}}{\sigma_i} = \frac{\tau_{ij} - m_j}{\sigma_j} = \frac{\Delta_{ij}^z}{\sigma_i + \sigma_j}. \tag{S16}$$

By Lemma A.4, the centered scalar projection $Y_i - m_i$ is sub-Gaussian with proxy scale $\kappa\sigma_i$. Applying the Chernoff tail bound gives

$$\Pr(Y_i \leq \tau_{ij}) = \Pr(m_i - Y_i \geq m_i - \tau_{ij}) \tag{S17}$$

$$\leq \exp\left[-\frac{(m_i - \tau_{ij})^2}{2\kappa^2\sigma_i^2}\right] \tag{S18}$$

$$= \exp\left[-\frac{(\Delta_{ij}^z)^2}{2\kappa^2(\sigma_i + \sigma_j)^2}\right]. \tag{S19}$$

The same argument yields the identical bound for $\Pr(Y_j \geq \tau_{ij})$. For any deterministic tie-breaking rule at $\tau_{ij}$, the actual error events are contained in the corresponding inclusive tail events. Therefore,

$$\mathcal{E}_{ij}^{\mathrm{dir}}(\mathbf{W}) \leq \frac{1}{2}\left[\Pr(Y_i \leq \tau_{ij}) + \Pr(Y_j \geq \tau_{ij})\right] \tag{S20}$$

$$\leq \exp\left[-\frac{(\Delta_{ij}^z)^2}{2\kappa^2(\sigma_i + \sigma_j)^2}\right]. \tag{S21}$$

$\square$

*Remark* A.6 (Degenerate directional variances). If $\sigma_i = 0 < \sigma_j$, Assumption A.3 implies $Y_i = m_i$ almost surely. Choosing the threshold $\tau = m_i$ and assigning a tie to class $i$ gives zero error for class $i$ and $\Pr(Y_j \geq m_i) \leq \exp[-(\Delta_{ij}^z)^2/(2\kappa^2\sigma_j^2)]$ for class $j$. The case $\sigma_j = 0 < \sigma_i$ is symmetric, and if both variances are zero the two projected classes are perfectly separated whenever $\Delta_{ij}^z > 0$. Hence the bound in Proposition A.5 extends to zero-variance cases with the appropriate tie convention.

**Corollary A.7** (Connection to the MODO score)**.** *For*

$$R_{ij}^z = \frac{(\Delta_{ij}^z)^2}{\alpha^2(\sigma_i + \sigma_j)^2 + \epsilon}, \qquad \alpha > 0,\ \epsilon > 0, \tag{S22}$$

*we have*

$$\mathcal{E}_{ij}^{\mathrm{dir}}(\mathbf{W}) \leq \exp\left(-\frac{\alpha^2}{2\kappa^2} R_{ij}^z\right). \tag{S23}$$

*Proof.* When $\sigma_i + \sigma_j > 0$, $\epsilon > 0$ implies

$$\frac{(\Delta_{ij}^z)^2}{(\sigma_i + \sigma_j)^2} \geq \alpha^2 R_{ij}^z. \tag{S24}$$

Substitution into Equation (S15), together with the degenerate-variance remark above, proves the claim. If $\sigma_i = \sigma_j = 0$, the directional error is zero and the inequality is immediate because the practical score remains finite for $\epsilon > 0$. $\square$

The bound stated in the main text corresponds to the normalized calibration $\kappa = 1$. Equation (S23) gives the corresponding generalization for $\kappa \geq 1$.

Corollary A.7 gives the precise scope of the risk interpretation. The bound concerns the directional classifier induced by the mean-displacement axis; it is not asserted to equal the error of the final multiclass GDA classifier. Its role is to provide a moment-computable certificate for identifying and improving locally confusable class pairs.

## A.3 Exponential Aggregation as a Smooth Worst-Pair Objective

Let $\mathcal{P}_t$ contain $K = |\mathcal{P}_t|$ unordered class pairs, and write $R_k$ for the score of pair $k$. MODO minimizes

$$\mathcal{L}_{\mathrm{sep}} = \frac{1}{K} \sum_{k=1}^{K} \exp(-R_k). \tag{S25}$$

Because $K$ is fixed within an incremental task, minimizing $\mathcal{L}_{\mathrm{sep}}$ is equivalent to maximizing the standard unit-temperature soft minimum

$$\Phi(\mathbf{W}) = -\log \sum_{k=1}^{K} \exp(-R_k) = -\log \mathcal{L}_{\mathrm{sep}} - \log K. \tag{S26}$$

**Proposition A.8** (Soft minimum bound)**.** *Let $R_{\min} = \min_k R_k$. Then*

$$R_{\min} - \log K \leq \Phi(\mathbf{W}) \leq R_{\min}. \tag{S27}$$

*Proof.* Since $R_k \geq R_{\min}$ for every $k$,

$$\exp(-R_{\min}) \leq \sum_{k=1}^{K} \exp(-R_k) \leq K \exp(-R_{\min}). \tag{S28}$$

Applying $-\log$ gives Equation (S27). $\square$

The same interpretation is visible in the normalized sensitivity of $\Phi$. For each pair,

$$\frac{\partial \Phi}{\partial R_k} = \omega_k, \qquad \omega_k = \frac{\exp(-R_k)}{\sum_{\ell=1}^{K} \exp(-R_\ell)}. \tag{S29}$$

The weights satisfy $\omega_k \geq 0$ and $\sum_k \omega_k = 1$. Moreover, for $R_a < R_b$,

$$\frac{\omega_a}{\omega_b} = \exp(R_b - R_a) > 1. \tag{S30}$$

Thus, the objective is exactly equivalent, up to the task-dependent constant $\log K$, to maximizing the unit-temperature soft minimum of the pairwise scores. The coefficients $\omega_k$ emphasize lower-scoring pairs, without implying that the complete gradient contribution is determined by $\omega_k$ alone.

## A.4 Metric Form and Invariances of DOL Optimization

The DOL is parameterized by $\mathbf{W}$, but its separation objective depends only on the geometry induced by $\mathbf{W}$. For $c \in \{i, j\}$, let $r^z_{c,ij}$ denote the directional standard deviation of class $c$ along $\mathbf{u}^z_{ij}$. Let

$$\mathbf{M} = \mathbf{W}^\top \mathbf{W} \succeq 0, \qquad \mathbf{d}_{ij} = \mu_i - \mu_j. \tag{S31}$$

**Proposition A.9** (Metric representation)**.** *Define*

$$D_{ij}(\mathbf{M}) = \mathbf{d}_{ij}^\top \mathbf{M} \mathbf{d}_{ij} \tag{S32}$$

*and*

$$A_{c,ij}(\mathbf{M}) = \mathbf{d}_{ij}^\top \mathbf{M} \Sigma_c \mathbf{M} \mathbf{d}_{ij}. \tag{S33}$$

*For $D_{ij}(\mathbf{M}) > 0$,*

$$\|\mathbf{d}^z_{ij}\|_2^2 = D_{ij}(\mathbf{M}), \qquad (r^z_{c,ij})^2 = \frac{A_{c,ij}(\mathbf{M})}{D_{ij}(\mathbf{M})}, \tag{S34}$$

*and the MODO score can be written as*

$$R_{ij}(\mathbf{M}) = \frac{D_{ij}(\mathbf{M})^2}{\alpha^2 \left( \sqrt{A_{i,ij}(\mathbf{M})} + \sqrt{A_{j,ij}(\mathbf{M})} \right)^2 + \epsilon D_{ij}(\mathbf{M})}. \tag{S35}$$

*If $D_{ij}(\mathbf{M}) = 0$, we set $R_{ij}(\mathbf{M}) = 0$ by the collapsed-pair convention above. Consequently, the separation objective depends on $\mathbf{W}$ only through $\mathbf{M} = \mathbf{W}^\top \mathbf{W}$.*

*Proof.* The transformed mean displacement is $\mathbf{d}^z_{ij} = \mathbf{W} \mathbf{d}_{ij}$, so

$$\|\mathbf{d}^z_{ij}\|_2^2 = \mathbf{d}_{ij}^\top \mathbf{W}^\top \mathbf{W} \mathbf{d}_{ij} = D_{ij}(\mathbf{M}). \tag{S36}$$

Using $\mathbf{u}^z_{ij} = \mathbf{W} \mathbf{d}_{ij} / \sqrt{D_{ij}(\mathbf{M})}$ and $\Sigma^z_c = \mathbf{W} \Sigma_c \mathbf{W}^\top$, we obtain

$$(r^z_{c,ij})^2 = (\mathbf{u}^z_{ij})^\top \Sigma^z_c \mathbf{u}^z_{ij} \tag{S37}$$

$$= \frac{\mathbf{d}_{ij}^\top \mathbf{W}^\top \mathbf{W} \Sigma_c \mathbf{W}^\top \mathbf{W} \mathbf{d}_{ij}}{D_{ij}(\mathbf{M})} \tag{S38}$$

$$= \frac{A_{c,ij}(\mathbf{M})}{D_{ij}(\mathbf{M})}. \tag{S39}$$

For $D_{ij}(\mathbf{M}) > 0$, substituting these identities into the definition of $R^z_{ij}$ and multiplying numerator and denominator by $D_{ij}(\mathbf{M})$ gives Equation (S35). The case $D_{ij}(\mathbf{M}) = 0$ is covered by the stated convention. $\square$

**Corollary A.10** (Equivalent DOL parameterizations)**.** *If $\mathbf{W}_1^\top \mathbf{W}_1 = \mathbf{W}_2^\top \mathbf{W}_2$, then they produce identical pairwise scores and identical separation losses. In particular, for any orthogonal matrix $\mathbf{U}$,*

$$\mathcal{L}_{\mathrm{sep}}(\mathbf{U}\mathbf{W}) = \mathcal{L}_{\mathrm{sep}}(\mathbf{W}). \tag{S40}$$

*For noncollapsed pairs, when $\epsilon = 0$, the scores are also invariant to global scaling:*

$$R_{ij}(a\mathbf{W}) = R_{ij}(\mathbf{W}), \qquad a > 0. \tag{S41}$$

*Proof.* The first statement follows directly from Proposition A.9. For orthogonal $\mathbf{U}$, $(\mathbf{U}\mathbf{W})^\top (\mathbf{U}\mathbf{W}) = \mathbf{W}^\top \mathbf{W}$. For global scaling, $D_{ij}$ scales as $a^2$ and every $A_{c,ij}$ scales as $a^4$; when $\epsilon = 0$, these factors cancel in Equation (S35). $\square$

With the practical choice $\epsilon > 0$, global scale is not exactly identifiable. For a fixed noncollapsed geometry,

$$R_{ij}(a\mathbf{W}) = \frac{a^2 \|\mathbf{d}^z_{ij}\|_2^2}{a^2 \alpha^2 (r^z_{i,ij} + r^z_{j,ij})^2 + \epsilon}, \tag{S42}$$

which is nondecreasing in $a$. If the directional spread is positive, $R_{ij}(a\mathbf{W})$ approaches the corresponding $\epsilon = 0$ value as $a \to \infty$. Thus, the theoretically meaningful object is the induced geometry rather than the norm of a particular factor $\mathbf{W}$.

## A.5 Closed-Form GDA and the Role of Regularization

After DOL optimization, let $\bar{\Sigma}^z = C^{-1} \sum_{c=1}^{C} \Sigma_c^z$. Define

$$\widetilde{\Sigma}^z = \frac{1}{d} \left[ C(\bar{\Sigma}^z + \epsilon_{\mathrm{GDA}} \mathbf{I}_d) + \mathrm{tr}(\bar{\Sigma}^z) \mathbf{I}_d \right]. \tag{S43}$$

The precision matrix used by MODO is $\mathbf{Q} = (\widetilde{\Sigma}^z)^\dagger$. Because $\epsilon_{\mathrm{GDA}} > 0$, the matrix is positive definite in exact arithmetic; the pseudoinverse is retained for numerical robustness.

**Proposition A.11** (Shared-covariance Gaussian discriminant)**.** *Suppose*

$$Z \mid Y = c \sim \mathcal{N}(\mu_c^z, \widetilde{\Sigma}^z) \tag{S44}$$

*with prior $\pi_c$. Up to terms independent of $c$, the log posterior is*

$$s_c(\mathbf{z}) = \mathbf{z}^\top \mathbf{Q} \mu_c^z - \frac{1}{2} (\mu_c^z)^\top \mathbf{Q} \mu_c^z + \log \pi_c. \tag{S45}$$

*Proof.* The class-conditional log density is

$$\log p(\mathbf{z} \mid c) = -\frac{1}{2} (\mathbf{z} - \mu_c^z)^\top \mathbf{Q} (\mathbf{z} - \mu_c^z) + \mathrm{const} \tag{S46}$$

$$= \mathbf{z}^\top \mathbf{Q} \mu_c^z - \frac{1}{2} (\mu_c^z)^\top \mathbf{Q} \mu_c^z - \frac{1}{2} \mathbf{z}^\top \mathbf{Q} \mathbf{z} + \mathrm{const}. \tag{S47}$$

The final quadratic term is shared by all classes. Adding $\log \pi_c$ and removing class-independent terms gives Equation (S45). Under uniform priors, $\log \pi_c$ is also common to all classes and does not affect the argmax decision. $\square$

A natural question is whether an invertible linear DOL merely changes coordinates before GDA. For a nonsingular pooled covariance and without covariance regularization, this would indeed be the case. The actual shrinkage readout used by MODO breaks this invariance in general.

**Proposition A.12** (Interaction between DOL and regularized GDA)**.** *Let $\bar{\Sigma}$ be the class-averaged covariance before DOL, assume $\mathbf{W}$ is invertible, and let $\mathbf{M} = \mathbf{W}^\top \mathbf{W}$. Define*

$$\lambda_{\mathbf{W}} = C \epsilon_{\mathrm{GDA}} + \mathrm{tr}(\mathbf{W} \bar{\Sigma} \mathbf{W}^\top). \tag{S48}$$

*The regularized GDA score after DOL is equivalent to applying, in the original feature coordinates, the precision metric*

$$\mathbf{H}_{\mathbf{W}} = \mathbf{W}^\top \mathbf{Q} \mathbf{W} = d \left[ C \bar{\Sigma} + \lambda_{\mathbf{W}} \mathbf{M}^{-1} \right]^{-1}. \tag{S49}$$

*If, in addition, $\bar{\Sigma} \succ 0$, then removing both regularization terms gives $\mathbf{H}_{\mathbf{W}} = (d/C) \bar{\Sigma}^{-1}$, which is independent of $\mathbf{W}$. Under the uniform priors used by MODO, the positive factor $d/C$ does not affect the argmax decision.*

*Proof.* Since $\bar{\Sigma}^z = \mathbf{W} \bar{\Sigma} \mathbf{W}^\top$, the precision in the transformed space is

$$\mathbf{Q} = d \left[ C \mathbf{W} \bar{\Sigma} \mathbf{W}^\top + \lambda_{\mathbf{W}} \mathbf{I}_d \right]^{-1}. \tag{S50}$$

For invertible $\mathbf{W}$,

$$C \mathbf{W} \bar{\Sigma} \mathbf{W}^\top + \lambda_{\mathbf{W}} \mathbf{I}_d \tag{S51}$$

$$= \mathbf{W} \left[ C \bar{\Sigma} + \lambda_{\mathbf{W}} \mathbf{W}^{-1} \mathbf{W}^{-\top} \right] \mathbf{W}^\top. \tag{S52}$$

Taking the inverse and pulling the precision back through $\mathbf{W}$ yields

$$\mathbf{W}^\top \mathbf{Q} \mathbf{W} = d \left[ C \bar{\Sigma} + \lambda_{\mathbf{W}} \mathbf{W}^{-1} \mathbf{W}^{-\top} \right]^{-1} \tag{S53}$$

$$= d \left[ C \bar{\Sigma} + \lambda_{\mathbf{W}} \mathbf{M}^{-1} \right]^{-1}. \tag{S54}$$

If the regularization terms are removed and $\bar{\Sigma} \succ 0$, then $\mathbf{Q} = (d/C)(\mathbf{W} \bar{\Sigma} \mathbf{W}^\top)^{-1}$, and

$$\mathbf{W}^\top \mathbf{Q} \mathbf{W} = \frac{d}{C} \bar{\Sigma}^{-1}. \tag{S55}$$

Thus, when the pooled covariance is nonsingular and priors are uniform, unregularized shared-covariance GDA is invariant to invertible linear coordinate changes at the decision level. The actual MODO readout instead uses $\mathbf{M}$ (and the scalar $\lambda_{\mathbf{W}}$) to induce an anisotropic shrinkage geometry in the original feature space. $\square$

Proposition A.12 clarifies the division of roles in MODO. The separation loss learns a moment-supervised metric that improves difficult local pairs, while the shrinkage GDA readout converts the optimized moments into a stable multiclass classifier. The two stages use the same optimized statistics, but the directional pairwise bound is not presented as a direct bound on the final multiclass error.

# B Implementation and Evaluation Protocol

## B.1 Implementation Details

Unless otherwise specified, we use CLIP ViT-B/16 pre-trained on LAION-400M Ilharco et al. (2021) and randomly shuffle the class order using a fixed seed (1993), following prior PTM-based CIL studies Zhou et al. (2025b,a); Li et al. (2026). The image encoder is kept frozen throughout incremental learning. For each task, features of current-task samples are extracted once, class means and covariances are computed and stored, and the DOL matrix is optimized for 15 epochs using Adam with learning rate $10^{-3}$. We use $\alpha = 1.0$ and $\epsilon = 10^{-8}$ for the separability score in all main experiments unless otherwise specified. The GDA readout is then recomputed in closed form from the optimized moments. No old images are stored or replayed.

## B.2 Dataset and Split Details

Following the established PTM-based CIL protocol, we use 100 classes for CIFAR-100, Aircraft, Cars, Food-101, and UCF-101; 200 classes for CUB-200, ObjectNet, and ImageNet-R; and 300 classes for SUN-397. Each benchmark is evaluated under two incremental settings. The 100-class benchmarks use B0 Inc10 and B50 Inc10, the 200-class benchmarks use B0 Inc20 and B100 Inc20, and SUN uses B0 Inc30 and B150 Inc30. Here, B$m$ Inc$n$ denotes a split with $m$ initial base classes and $n$ new classes introduced at each incremental

task. $\mathcal{A}_b$ denotes the accuracy over all seen classes after task $b$, and $B$ is the total number of tasks.

To ensure reproducibility and consistency with existing PTM-based CIL studies, we follow the fixed class-order protocol adopted by prior work Rebuffi et al. (2017): class order is randomly shuffled with a fixed seed of 1993, and the same ordering is applied across all methods.

# C How Does DOL Improve Continual Recognition?

The following analyses examine both the mechanism and the consequences of distribution optimization. We first distinguish local hard-pair improvement from global changes over all class pairs. We then isolate the roles of learned optimization and covariance-aware directional spread. Finally, we test whether the resulting geometric changes translate into broader class-wise gains and fewer prediction-level confusions.

## C.1 Local versus Global Separability

Table S1 summarizes final-task separability over all class pairs and characterizes the global change in the frozen feature geometry. Because an all-pair mean can obscure the behavior of the least separable pairs, difficulty-resolved separability is examined together with prediction-level hard-pair confusion in Section C.3.

DOL increases the all-pair mean separability on seven of the nine benchmarks, with an average change of $+0.73$. LDA improves the mean only on Aircraft and decreases it on the remaining eight benchmarks, yielding an average change of $-6.34$. This contrast shows that a global scatter-based transformation can substantially distort the frozen feature geometry, whereas the hard-pair-aware objective produces a more selective change.

The results on UCF and Cars provide an important qualification. Their all-pair means decrease slightly after DOL, showing that the global mean alone cannot characterize difficulty-dependent changes. MODO does not uniformly enlarge every pairwise margin; instead, it assigns stronger optimization pressure to locally overlapping pairs and allows already well-separated relationships to change less. The hard-pair analysis below therefore evaluates separability by pair difficulty and connects it to prediction-level confusion.

## C.2 Why Is the Proposed Objective Necessary?

The two variants provide controls for an arbitrary linear transformation and a covariance-free mean-separation objective. Both retain the same frozen features, moment pool, and final readout as MODO.

**Mean-only DOL.** This variant removes covariance-aware directional spread from the objective and optimizes only class-mean separation. The DOL matrix is initialized as $\mathbf{I}_d$ at each task and trained with Adam for 15 epochs. Let

$$v_c = \mathbf{W}\mu_c, \tag{S56}$$

and

$$\hat{v}_c = \frac{v_c}{\|v_c\|_2}. \tag{S57}$$

The mean-only loss is

$$\mathcal{L}_{\mathrm{mean}} = \frac{1}{|\mathcal{P}_t|} \sum_{(i,j)\in\mathcal{P}_t} \hat{v}_i^\top \hat{v}_j. \tag{S58}$$

Minimizing this loss reduces the average cosine alignment among transformed class means. Unlike MODO, this variant completely ignores class covariances and therefore cannot measure whether two classes overlap along their connecting direction.

| Dataset | Raw $\bar{R}$ | DOL $\bar{R}$ | LDA $\bar{R}$ | DOL $\Delta$ | LDA $\Delta$ |
| --- | --- | --- | --- | --- | --- |
| Air. | 11.03 | 13.67 | 12.07 | +2.64 | +1.04 |
| Img-R | 11.41 | 13.43 | 8.52 | +2.02 | -2.89 |
| ObjNet | 5.35 | 7.24 | 3.33 | +1.89 | -2.02 |
| SUN | 28.07 | 29.75 | 15.97 | +1.68 | -12.10 |
| CIFAR | 13.71 | 15.02 | 9.32 | +1.31 | -4.39 |
| Food | 12.83 | 13.92 | 7.38 | +1.09 | -5.45 |
| CUB | 31.68 | 32.02 | 20.10 | +0.34 | -11.58 |
| UCF | 37.63 | 36.07 | 24.31 | -1.56 | -13.32 |
| Cars | 35.43 | 32.58 | 29.11 | -2.85 | -6.32 |
| Average | | | | +0.73 | -6.34 |

Table S1: Pairwise separability statistics on the final task using all seen classes. The score follows the margin-over-directional-spread definition in the main text, and $\bar{R}$ denotes its mean over all seen-class pairs. $\Delta$ denotes the change relative to raw features.

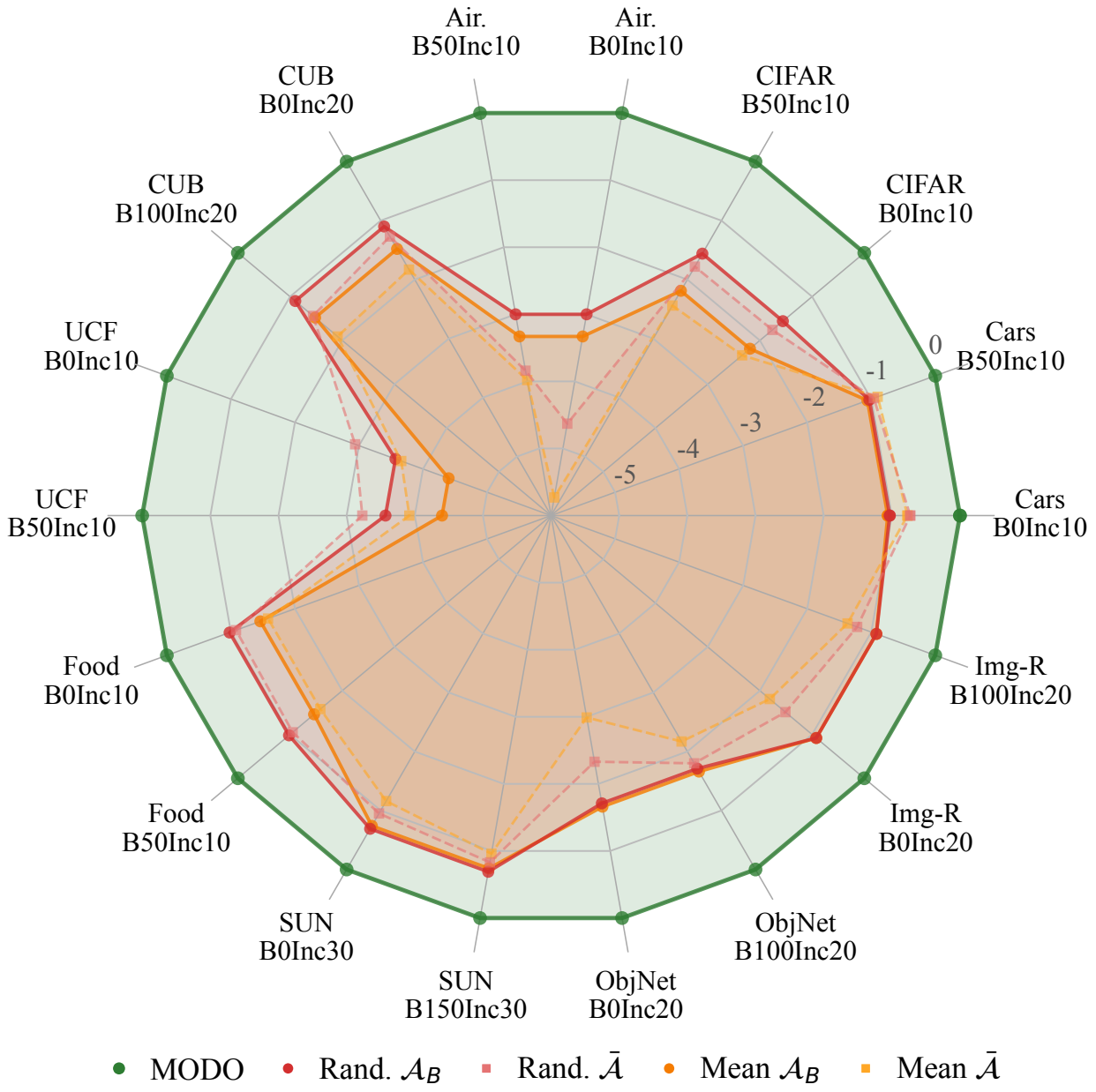



Figure S1: Objective ablation of DOL. Values denote performance drops relative to MODO across all split settings.

**Random Transform.** This variant ablates the training process of DOL. Instead of optimizing $\mathbf{W}$, we use a fixed random perturbation of the identity matrix:

$$\mathbf{W} = \mathbf{I}_d + \frac{0.1}{\sqrt{d}} \mathbf{A}, \tag{S59}$$

where each entry of $\mathbf{A}$ is sampled from a standard normal distribution. The matrix is fixed after initialization, and no parameters are optimized. This variant tests whether the gain comes from the proposed distribution optimization learned from retained moments, rather than from applying an arbitrary linear perturbation to the feature space.

Figure S1 shows consistent performance drops for both alternatives across the evaluated incremental settings. The result of Random Transform indicates that an arbitrary linear perturbation is insufficient to reproduce the gain. The result of Mean-Only DOL likewise indicates that a covariance-free mean-separation objective is insufficient. Together, the ablations support the contributions of learned transformation and covariance-aware directional overlap.

## C.3 From Distribution Geometry to Recognition

The preceding results establish that DOL primarily changes difficult local relationships. We next examine whether this geometric effect improves recognition at both the class level and the hard-pair level.

| Dataset | Max Up | Max Dn | Mean Up | Mean Dn | Mean All | $n_{\text{up}}$ | $n_{\text{dn}}$ |
|---|---|---|---|---|---|---|---|
| Cars | +28.89 | -8.57 | +7.41 | -3.83 | +3.69 | 57 | 14 |
| CIFAR | +29.00 | -2.00 | +5.29 | -1.50 | +4.17 | 80 | 4 |
| Air. | +42.43 | -18.18 | +14.98 | -6.46 | +10.93 | 76 | 7 |
| CUB | +37.50 | -22.22 | +14.58 | -11.22 | +3.94 | 74 | 26 |
| UCF | +42.11 | -5.56 | +12.41 | -4.02 | +6.05 | 51 | 7 |
| Food | +13.59 | -2.37 | +3.66 | -1.30 | +2.40 | 73 | 21 |
| SUN | +34.62 | -16.67 | +6.15 | -4.56 | +2.21 | 156 | 65 |
| ObjNet | +35.72 | -27.28 | +10.67 | -6.26 | +7.20 | 149 | 24 |
| Img-R | +42.86 | -15.79 | +9.57 | -4.83 | +5.88 | 134 | 22 |

Table S2: Dataset-level statistics of per-class final accuracy changes between MODO and Proto. Positive values indicate improvement over prototype recognition. $n_{\text{up}}$ and $n_{\text{dn}}$ denote the numbers of classes with positive and negative changes, respectively.

**Class-wise effects.** Table S2 and Figure S2 show that the gains are not produced by a small number of outlier classes. On every benchmark, the number of improved classes exceeds the number of degraded classes, and the mean class-wise change remains positive. The largest average improvements occur on Aircraft ($+10.93$), ObjectNet ($+7.20$), and ImageNet-R ($+5.88$). CIFAR exhibits the most consistent class-wise pattern, with $80$ improved classes and only $4$ degraded classes.

The negative tails on datasets such as CUB and ObjectNet show that the complete MODO pipeline does not improve every class uniformly. Nevertheless, the positive dataset-level means and the predominance of improved classes indicate that the end-to-end changes are beneficial overall rather than being driven by isolated gains.

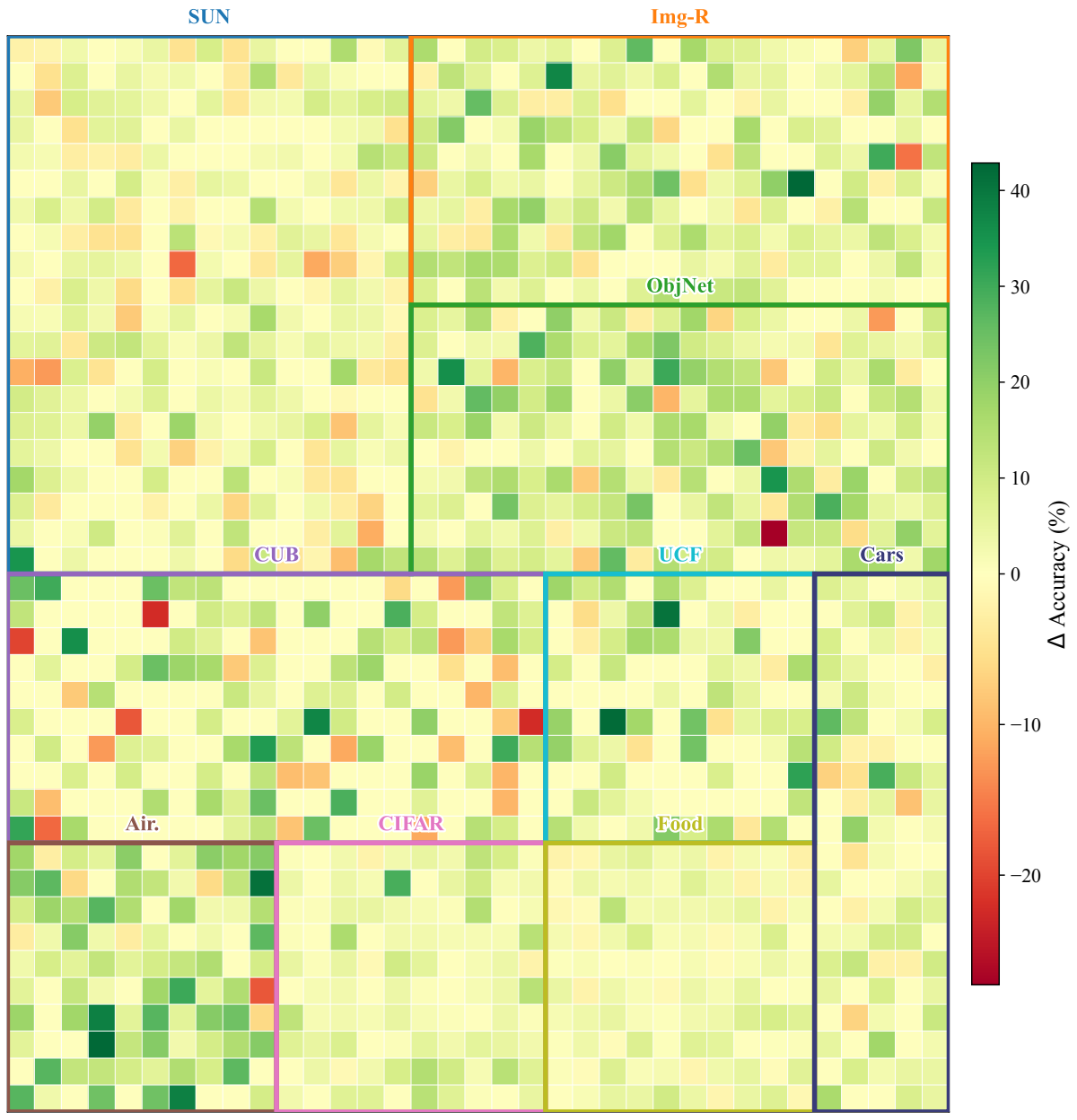


Figure S2: Class-wise final accuracy changes of MODO over Proto. Positive values indicate classes improved by MODO, while negative values indicate classes degraded relative to Proto.

**Hard-pair separability and confusion.** Figure S3 resolves the separability change according to pair difficulty, while Table S3 measures prediction-level confusion on hard pairs selected by the lowest raw $R$ values. Together, they connect the local geometry targeted by DOL to actual prediction errors.

At both the second and final incremental tasks, applying DOL before either Proto or GDA reduces confused test samples and confused class pairs on every benchmark. Macro-averaged across datasets, DOL+GDA reduces top-10% confused samples by $45.9\%$ at the second task and $49.0\%$ at the final task. For top-20% hard pairs, the corresponding reductions are $45.4\%$ and $48.3\%$. The macro-average reductions in confused class pairs remain between $35.6\%$ and $37.0\%$ across both stages and hard-pair ranges.

The persistence of these reductions at the final task is important: the benefit remains after the complete label space has been introduced and the number of possible class pairs has grown substantially. Together with the separability curves, these results establish a consistent link from hard-pair-aware distribution optimization to fewer prediction-level confusions.

## C.4 Robustness to Hyperparameters and Class Orders

We evaluate robustness from two complementary perspectives. Hyperparameter sensitivity examines whether MODO requires

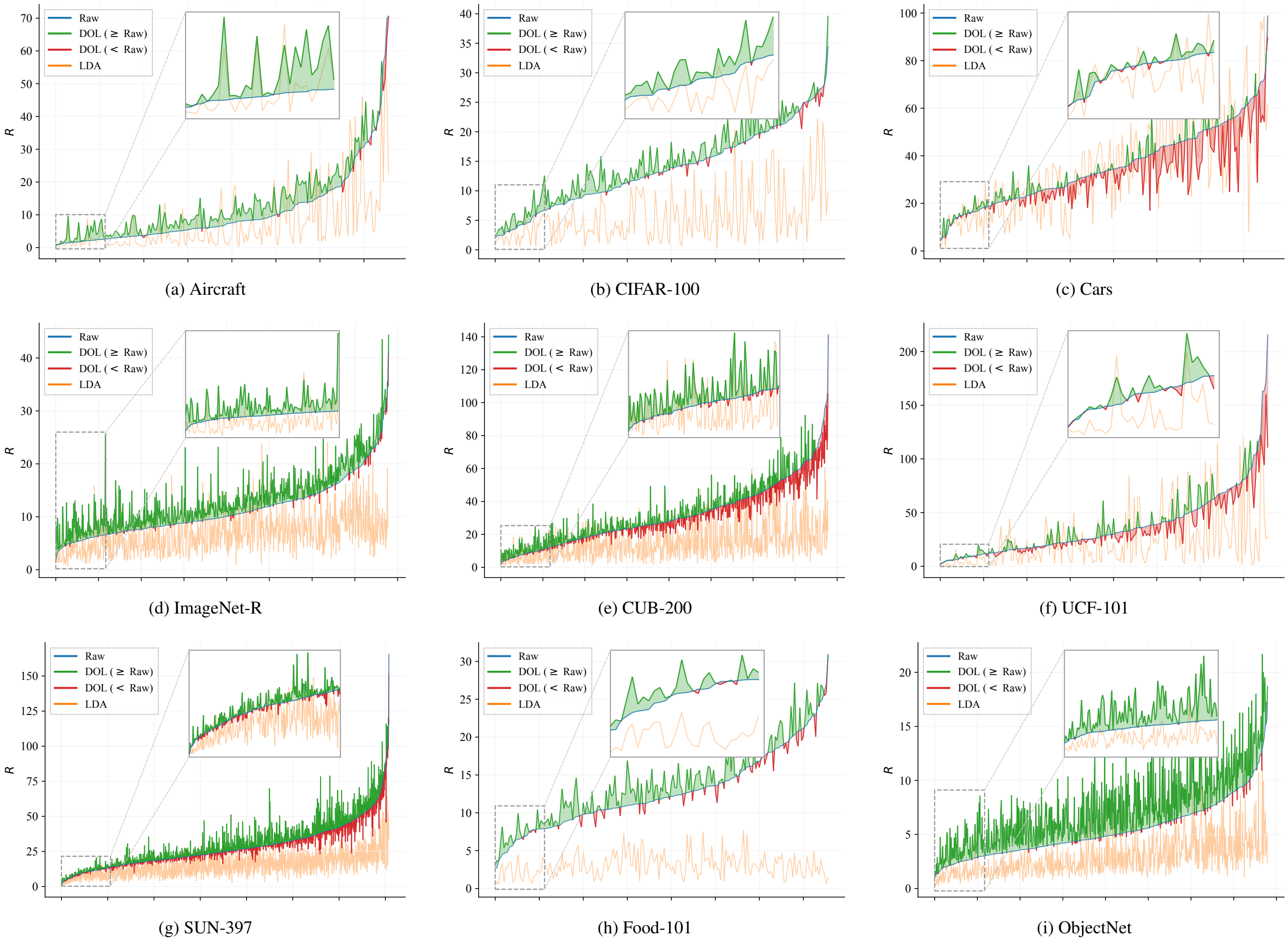



Figure S3: Complete hard-pair separability analysis on all nine benchmarks at the second incremental task under the corresponding base-from-zero setting. LDA and the DOL use the same output dimensionality. Class pairs are sorted by raw $R$ in ascending order. Across datasets, DOL mainly improves the low-$R$ region where hard pairs are concentrated, while changes in already well-separated regions are less pronounced.

careful optimization tuning, while the multi-seed experiment evaluates its stability under different incremental class orders.

**Class-order robustness.** Figure S4 reports the CIFAR-100 B0 Inc10 results over five class-order seeds from 1993 to 1997. MODO maintains the highest mean accuracy throughout the incremental sequence, and its advantage remains visible relative to the cross-seed variation. The advantage remains stable across the tested class orders on CIFAR-100 B0 Inc10.

**Hyperparameter sensitivity.** Figure S5 reports the sensitivity of MODO to the scale parameter $\alpha$ and the number of DOL optimization epochs $E$. The analysis covers four representative datasets under both B0 and base-with-initial-classes settings, and reports both average incremental accuracy $\bar{\mathcal{A}}$ and final accuracy $\mathcal{A}_B$. Performance generally improves as the number of optimization epochs increases, while $\alpha = 1.0$ and $\alpha = 2.0$ produce similar high-performing regions. Across all reported dataset–split–metric combinations, the default setting $(\alpha = 1.0, E = 15)$ remains within 0.5 percentage points of the best configuration. MODO shows limited sensitivity within the evaluated parameter range, and the default configuration remains consistently competitive.

# D Efficiency–Memory Trade-off

This section separates three quantities that are easily conflated: the number of parameters optimized at each task, the model-side state retained across tasks, and the statistical memory maintained for seen classes. MODO is advantageous in the first two quantities, while its use of full per-class covariances introduces larger class-dependent statistical memory. The following accounting therefore characterizes the cost profile rather than claiming uniformly lower storage. The shared frozen backbone is excluded throughout.

| Dataset | Stage | Top-10% Hard Pairs | | | | | | Top-20% Hard Pairs | | | | | |
|---|---|---|---|---|---|---|---|---|---|---|---|---|---|
| | | Proto | | DOL+P | | DOL+G | | Proto | | DOL+P | | DOL+G | |
| | | Samples | Pairs | Samples | Pairs | Samples | Pairs | Samples | Pairs | Samples | Pairs | Samples | Pairs |
| Air. | Second | 272 | 65 | 183 | 45 | 135 | 37 | 352 | 93 | 210 | 60 | 153 | 50 |
| | Final | 822 | 332 | 422 | 232 | 350 | 202 | 1,055 | 479 | 519 | 312 | 428 | 268 |
| Cars | Second | 25 | 11 | 19 | 9 | 17 | 7 | 28 | 13 | 20 | 10 | 18 | 9 |
| | Final | 338 | 99 | 230 | 87 | 192 | 65 | 347 | 107 | 236 | 93 | 200 | 73 |
| CIFAR | Second | 213 | 93 | 148 | 72 | 139 | 68 | 269 | 126 | 197 | 99 | 182 | 91 |
| | Final | 1,589 | 366 | 1,098 | 340 | 1,045 | 329 | 1,884 | 537 | 1,305 | 477 | 1,250 | 468 |
| CUB | Second | 83 | 36 | 51 | 25 | 33 | 20 | 101 | 49 | 61 | 31 | 43 | 25 |
| | Final | 164 | 139 | 79 | 73 | 54 | 52 | 189 | 164 | 92 | 86 | 63 | 61 |
| Food | Second | 147 | 74 | 90 | 47 | 85 | 45 | 179 | 101 | 116 | 70 | 114 | 69 |
| | Final | 2,455 | 428 | 1,822 | 398 | 1,827 | 398 | 2,933 | 684 | 2,226 | 651 | 2,202 | 636 |
| UCF | Second | 11 | 7 | 2 | 2 | 2 | 2 | 12 | 8 | 2 | 2 | 3 | 3 |
| | Final | 227 | 122 | 54 | 47 | 48 | 40 | 260 | 148 | 68 | 60 | 60 | 50 |
| SUN | Second | 404 | 96 | 303 | 83 | 284 | 78 | 427 | 112 | 326 | 97 | 298 | 89 |
| | Final | 3,493 | 1,170 | 2,698 | 1,018 | 2,548 | 978 | 3,699 | 1,358 | 2,876 | 1,176 | 2,716 | 1,128 |
| ObjNet | Second | 115 | 53 | 92 | 47 | 78 | 42 | 174 | 85 | 134 | 75 | 116 | 67 |
| | Final | 1,318 | 744 | 866 | 606 | 688 | 492 | 1,877 | 1,193 | 1,242 | 926 | 1,004 | 774 |
| Img-R | Second | 50 | 25 | 35 | 20 | 25 | 17 | 64 | 37 | 44 | 28 | 31 | 23 |
| | Final | 577 | 388 | 316 | 248 | 234 | 194 | 729 | 527 | 404 | 329 | 310 | 266 |

Table S3: Prediction-level confusion on top hard pairs at the second and final incremental tasks.

Top-10% and Top-20% hard pairs are selected at each stage using the lowest raw $R$ values. Samples and Pairs denote the numbers of confused test samples and confused class pairs, respectively. DOL+P and DOL+G denote DOL+Proto and DOL+GDA.

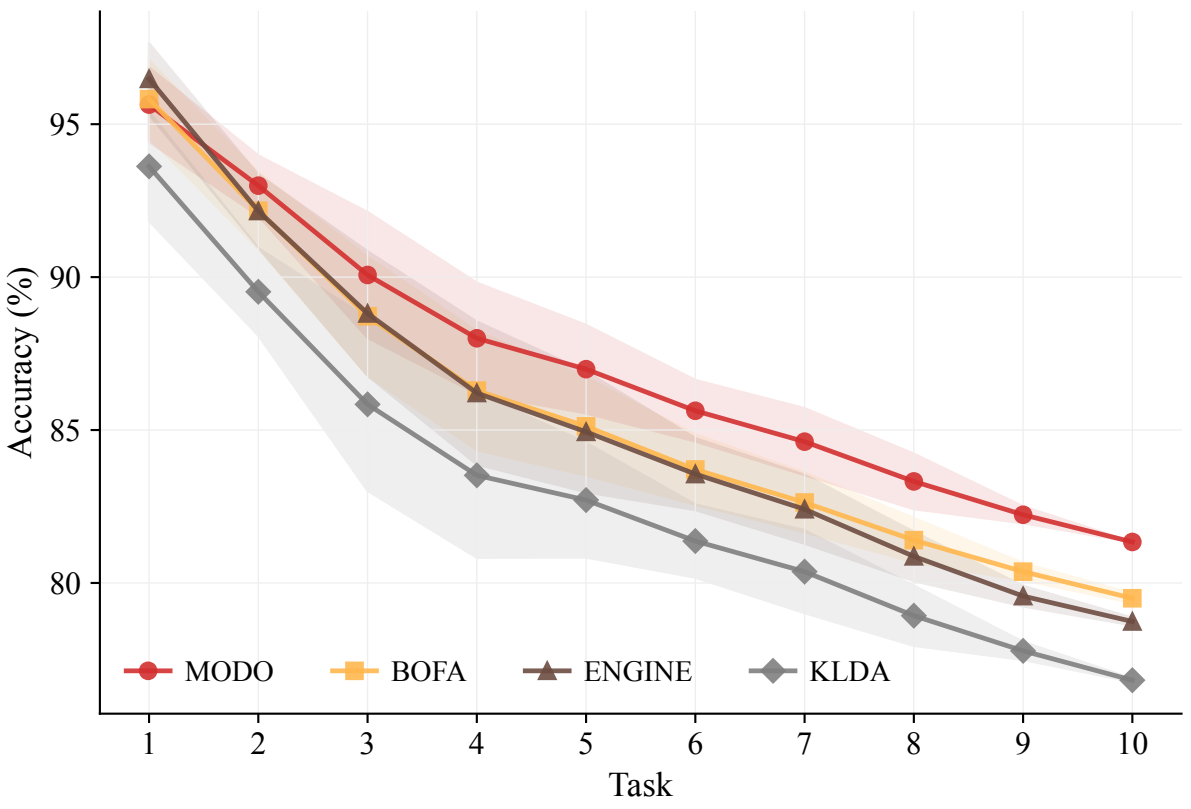


Figure S4: Multi-seed comparison on CIFAR-100 under the B0 Inc10 setting. Curves report the mean task-wise accuracy over five class-order seeds (1993–1997), and shaded regions denote one standard deviation.

## D.1 Per-Task Optimization Cost

Algorithm S1 computes the number of parameters optimized during one incremental task. This quantity measures the size of the optimization problem rather than the persistent state accumulated over the complete sequence.

MODO optimizes only one $512 \times 512$ DOL matrix, corresponding to $262{,}144$ trainable parameters per task. This is $38.5\%$ fewer than BOFA's $425{,}984$ parameters and $50.1\%$ fewer than ENGINE's $525{,}312$. Moreover, the DOL is optimized from retained class moments rather than repeatedly processing image mini-batches. The smaller optimization space and moment-based training together explain the lower training time reported in the main paper.

**Algorithm S1** Per-task trainable parameter accounting

**Require:** $d = 512$, $d_{\text{in}} = 768$, $d_{\text{out}} = 512$, and $K_t = 64$.

**MODO:**<br>
$P_{\text{MODO}} \leftarrow d^2$<br>
$P_{\text{MODO}} = 512 \times 512 = 262{,}144$

**BOFA:**<br>
$P_{\text{bridge}} \leftarrow d_{\text{in}} d_{\text{out}}$<br>
$P_{\text{lowrank}} \leftarrow K_t d_{\text{out}}$<br>
$P_{\text{BOFA}} \leftarrow d_{\text{in}} d_{\text{out}} + K_t d_{\text{out}}$<br>
$P_{\text{BOFA}} = 768 \times 512 + 64 \times 512 = 425{,}984$

**ENGINE:**<br>
$P_{\text{image}} \leftarrow d^2 + d$<br>
$P_{\text{text}} \leftarrow d^2 + d$<br>
$P_{\text{ENGINE}} \leftarrow 2(d^2 + d)$<br>
$P_{\text{ENGINE}} = 2(512^2 + 512) = 525{,}312$

**Ensure:** $P_{\text{MODO}} = 262{,}144$, $P_{\text{BOFA}} = 425{,}984$, and $P_{\text{ENGINE}} = 525{,}312$.

## D.2 Persistent Storage Cost

Algorithm S2 decomposes the persistent model-side and statistical state after $T$ incremental tasks. All quantities count stored floating-point values; float32 memory is obtained by multiplying by four bytes.

The task-level GDA moment component referenced in the main paper stores one mean vector and one covariance matrix per task, requiring $T(d_{\text{G}}^2 + d_{\text{G}})$ floating-point values. For $T = 10$ and $d_{\text{G}} = 768$, this corresponds to 5,905,920 float32 values, or approximately 22.5 MiB (23.6 MB). This component-level calculation is distinct from the complete persistent-state accounting in Algorithm S2.

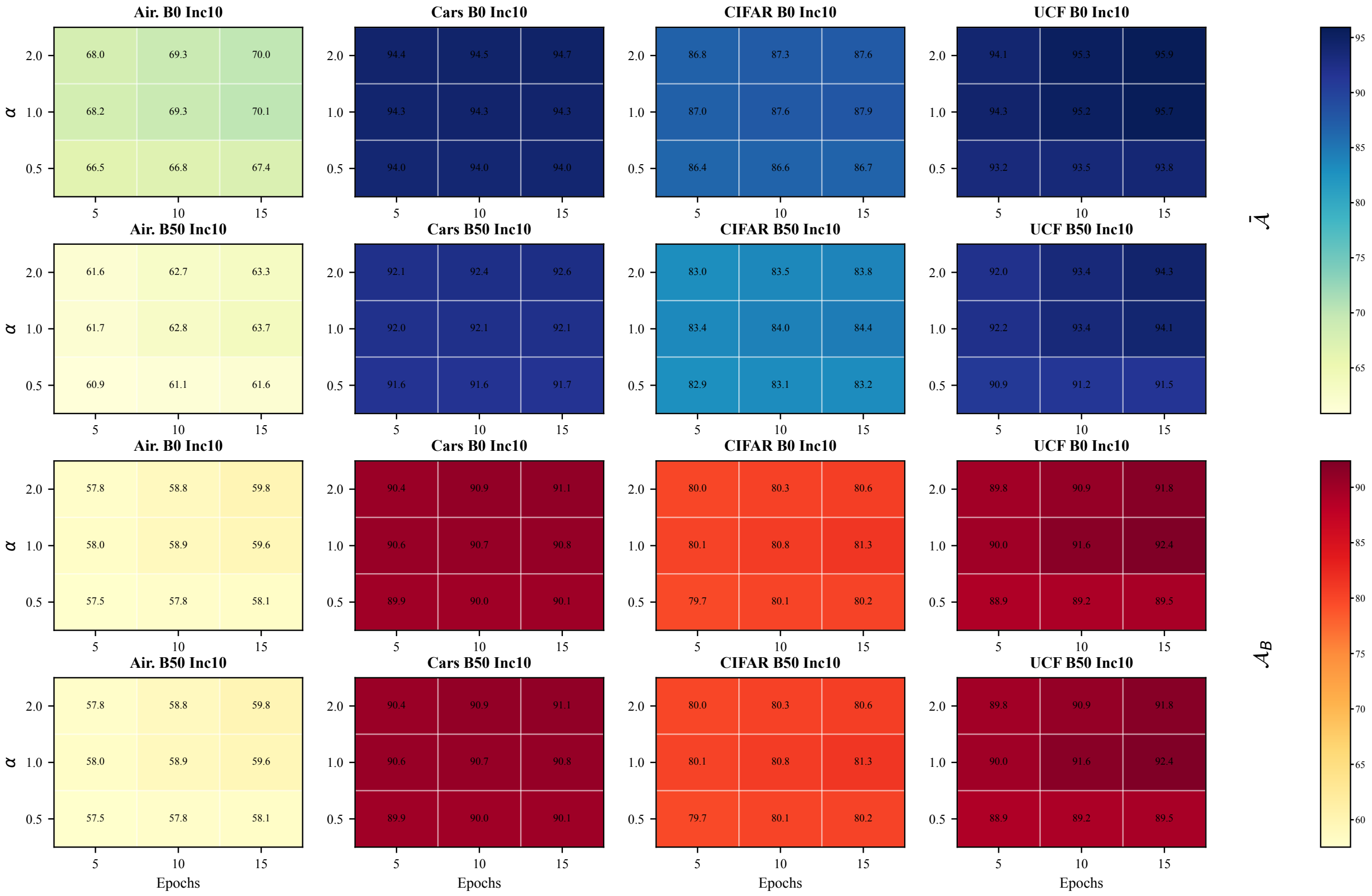


Figure S5: Hyperparameter sensitivity of MODO on four representative benchmarks under two incremental settings. Columns within each heatmap correspond to DOL optimization epochs $E \in \{5, 10, 15\}$, and rows correspond to $\alpha \in \{0.5, 1.0, 2.0\}$. The upper two rows of panels report average incremental accuracy $\bar{\mathcal{A}}$, while the lower two rows report final accuracy $\mathcal{A}_B$.

**Algorithm S2** Persistent storage accounting

**Require:** Feature dimension $d$; BOFA dimensions $d_{\mathrm{in}}$ and $d_{\mathrm{out}}$; number of seen classes $C$; number of tasks $T$; BOFA low-rank dimension $K_t$.

**MODO:**
- $N_{\mathrm{DOL}} \leftarrow d^2$ {one current DOL}
- $N_{\mathrm{mean}} \leftarrow dC$ {class means}
- $N_{\mathrm{cov}} \leftarrow d^2 C$ {class covariances}
- $N_{\mathrm{GDA}} \leftarrow d^2$ {pooled inverse covariance}
- $N_{\mathrm{MODO}} \leftarrow d^2 C + dC + 2d^2$

**BOFA:**
- $N_{\mathrm{task}} \leftarrow T\left(2d_{\mathrm{in}}^2 + d_{\mathrm{in}} d_{\mathrm{out}} + d_{\mathrm{out}} C\right)$
- $N_{\mathrm{lowrank}} \leftarrow K_t(d_{\mathrm{in}} + d_{\mathrm{out}})$
- $N_{\mathrm{GDA}} \leftarrow d_{\mathrm{in}}^2 + 2d_{\mathrm{in}} C + C$
- $N_{\mathrm{BOFA}} \leftarrow N_{\mathrm{task}} + N_{\mathrm{lowrank}} + N_{\mathrm{GDA}}$

**ENGINE:**
- $N_{\mathrm{adapter}} \leftarrow 2T(d^2 + d)$ {image and text adapters}
- $N_{\mathrm{stat}} \leftarrow d^2 + 3dC + C$
- $N_{\mathrm{ENGINE}} \leftarrow 2T(d^2 + d) + d^2 + 3dC + C$

For float32 storage, compute $M = 4N/2^{20}$ MiB.

**Ensure:** $N_{\mathrm{MODO}}$, $N_{\mathrm{BOFA}}$, and $N_{\mathrm{ENGINE}}$.

The dominant term for MODO is $Cd^2$, corresponding to one full covariance matrix per class. For a representative 100-class, 10-task setting with $d = 512$, the complete state counted above contains 26,789,888 float32 values, or approximately 102.2 MiB. Under the corresponding accounting, BOFA and ENGINE require approximately 65.1 MiB and 21.6 MiB, respectively. MODO is therefore not a prototype-memory method and does not minimize total persistent storage.

Its advantage instead lies in the structure of the retained state. Only one current DOL is stored, so the model-side transformation remains fixed at $d^2$ values rather than growing with the number of tasks. The class-dependent growth comes from explicit statistical memory, which allows old-class distributions to participate in later optimization without retaining old images or sampling pseudo features. MODO therefore exchanges per-class covariance storage for a smaller per-task optimization space, fixed model-side transformation storage, and image-free optimization of old and new class distributions.

Under CLIP ViT-B/16, MODO and ENGINE use $d = 512$, while BOFA operates its bridge-layer components with $d_{\mathrm{in}} = 768$ and $d_{\mathrm{out}} = 512$. Text features that can be recomputed from prompts at inference are excluded from the persistent-state count.



\end{document}